\newif\ifblindreview
\blindreviewfalse
\ifblindreview
  \PassOptionsToClass{anonymous,review}{acmart}
\fi
\documentclass[acmtog]{acmart}
\ifblindreview
  \newcommand{\PaperID}{PENDING}
  \acmSubmissionID{\PaperID}
  \newcommand{\CodeVFXShortTitle}{CodeVFX \textbullet{} Submission ID \PaperID}
\else
  \newcommand{\CodeVFXShortTitle}{CodeVFX: Programmable Proxies for Controllable and Editable Visual Effects}
\fi
\acmJournal{TOG}
\acmDOI{}
\usepackage{colortbl}
\setcopyright{none}
\newif\ifshowsupplement
\showsupplementtrue

\begin{document}
\title[\CodeVFXShortTitle]{CodeVFX: Programmable Proxies\texorpdfstring{\\}{ }for Controllable and Editable Visual Effects}
\ifblindreview\else
  \author{Yuxuan Zhang}
  \affiliation{\institution{The Chinese University of Hong Kong}\city{Hong Kong}\country{China}}
  \affiliation{\institution{Tencent}\country{China}}
  \author{Dongxia Liu}
  \affiliation{\institution{Tencent}\country{China}}
  \affiliation{\institution{Tsinghua University}\city{Beijing}\country{China}}
  \author{Jiaming Liu}
  \affiliation{\institution{Tencent}\country{China}}
  \author{Liwei Wang}
  \affiliation{\institution{The Chinese University of Hong Kong}\city{Hong Kong}\country{China}}
  \renewcommand{\shortauthors}{Zhang et al.}
\fi
\begin{abstract}
Visual effects (VFX) integrate synthetic events into filmed or generated scenes. However, existing video generation methods lack fine-grained controllability and editability, often requiring repeated sampling without guaranteeing satisfactory results. We introduce CodeVFX, a novel framework that unifies fine-grained control and multi-round editing of visual effects through programmable proxies. Our key insight is to encode an effect's timing, placement, and appearance in an executable program that both guides diffusion rendering and preserves creative decisions across revisions. To teach the renderer to translate simplified animations into detailed effects, we reconstruct executable Three.js scenes from finished VFX shots and pair their rendered RGB proxies with the original videos. We use the resulting VFXProxy40K dataset of approximately 40K temporally aligned pairs to adapt MiniMax-H3 to follow proxy dynamics while synthesizing fine visual detail. For new shots, a coding agent programs the effect from a first frame and a text instruction. To help the agent encode cues that the renderer can reliably reproduce, we introduce Inference Harness Adaptation. It uses feedback from a small set of rendered development shots to refine the agent's reusable programming guidelines once before inference. The rendered proxy serves as both a preview for the artist and a visual condition for diffusion rendering. Artists can iteratively refine the generated shot through natural language feedback. At each round, the agent modifies the parts of the existing program that govern the requested change and updates the prompt to preserve earlier requirements that still apply. The revised proxy and prompt then guide the next rendering of the shot. Extensive experiments demonstrate that CodeVFX improves fine-grained control over effect timing, placement, and appearance and enables efficient multi-round editing while preserving earlier constraints.
\par
\end{abstract}

\begin{teaserfigure}
    \centering
    \includegraphics[width=1.0\textwidth]{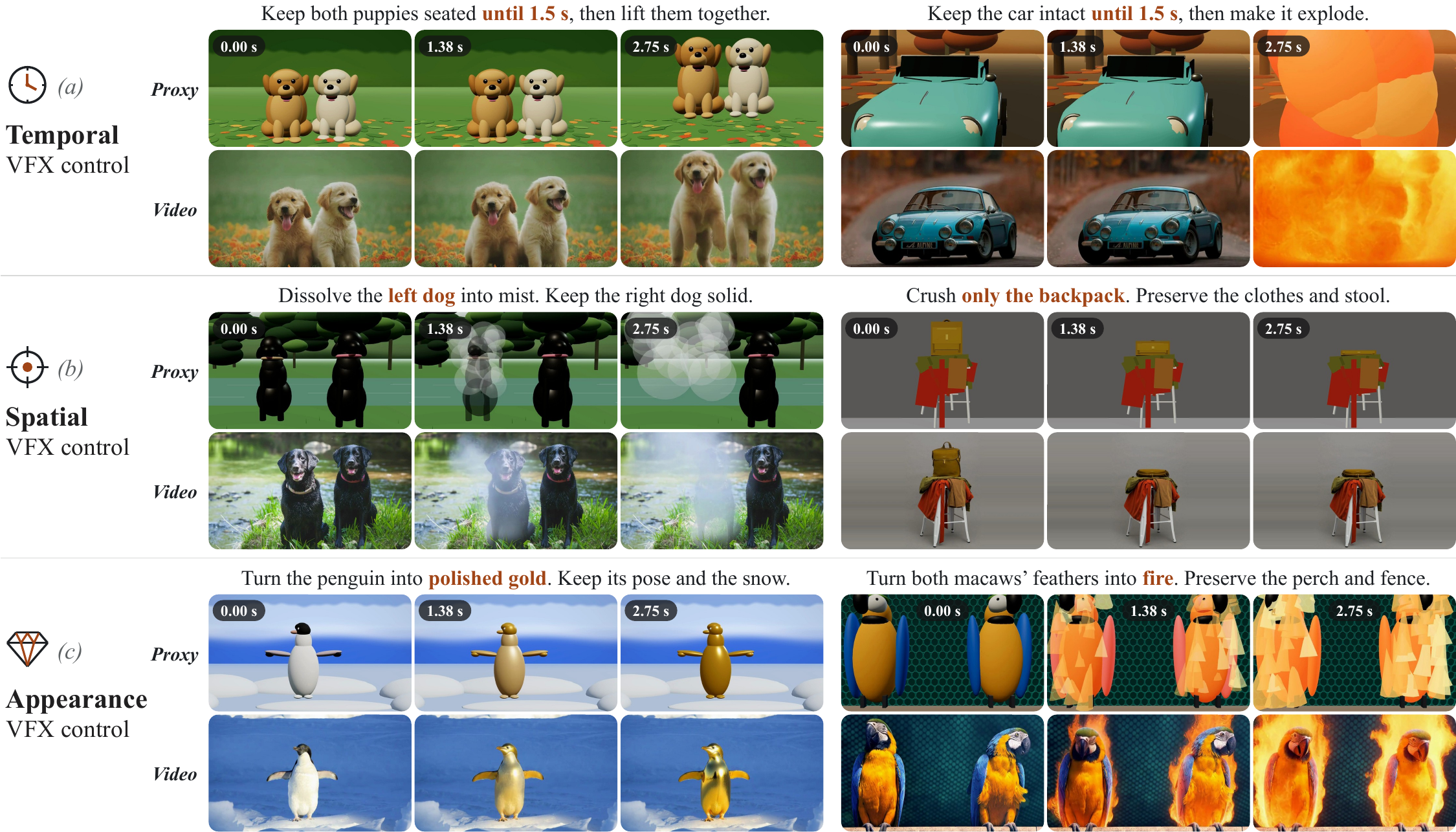}
    \caption{\textbf{Temporal, spatial, and appearance control with CodeVFX.}
    CodeVFX leverages programmable proxies to achieve fine-grained control over (a) the timing, (b) the spatial extent, and (c) the appearance of visual effects while preserving the visual consistency of non-target scene elements.}    \label{fig:teaser}
  \Description{A grid pairs prompts with proxy and generated frames for six examples of temporal, spatial, and appearance control.}
\end{teaserfigure}

\maketitle
\section{Introduction}
\label{sec:intro}

Visual effects (VFX) play a fundamental role in modern visual storytelling, enabling artists to create phenomena that are difficult or impossible to capture in the real world. Creating VFX is inherently an iterative process in which artists progressively refine how an effect looks, where it occurs, and how it unfolds over time. For example, an artist might melt only the middle toy in a row of three, then slow the transformation. Adding a golden sheen to the resulting puddle should preserve both the selected target and the revised timing. Such creative workflows demand fine-grained control over individual effect attributes and the ability to revise them independently across iterations. While procedural animation offers this flexibility, constructing scenes and programming their dynamics require substantial expertise and manual effort.

Recent advances in video diffusion models have substantially lowered the barrier to VFX creation~\cite{blattmann2023svd,vfxcreator,easyvfx}. Existing approaches leverage textual descriptions, spatial masks, temporal annotations, or reference videos to guide effect generation~\cite{vfxcreator,omnieffects,bian2025vap,vfxmaster,refvfx}. Despite these advances, the evolution of visual effects remains largely implicit in the generative process, limiting fine-grained control over their timing, placement, and appearance. Moreover, the absence of an explicit, editable representation makes it difficult to modify individual effect attributes while preserving previously established creative decisions. Consequently, achieving the desired effect often requires repeated prompt adjustments and resampling, making iterative VFX creation inefficient and unpredictable.

Our key insight is that the complexity of visual effects generation can be substantially reduced by decoupling \textbf{effect orchestration from photorealistic rendering}. While programming provides precise and deterministic control over spatial configurations, temporal dynamics, and appearance attributes, diffusion models possess powerful generative priors for synthesizing realistic textures, lighting, and intricate visual details. Motivated by their complementary strengths, we propose to represent visual effects as executable programs that explicitly describe how an effect evolves over time. Executing these programs produces lightweight proxy videos that capture the essential spatiotemporal structure and appearance transitions of the desired effects, leaving the synthesis of fine-grained visual details to the diffusion model. Crucially, the programmable nature of this representation makes individual effect attributes directly accessible and editable. By retaining the underlying program across iterations, artists can selectively modify specific aspects of an effect while reusing previously established scene configurations and animation logic, enabling fine-grained control and iterative refinement within a unified framework.

\begin{figure*}[t]
  \centering
  \includegraphics[width=1.0\textwidth,trim=0 32bp 0 8bp,clip]{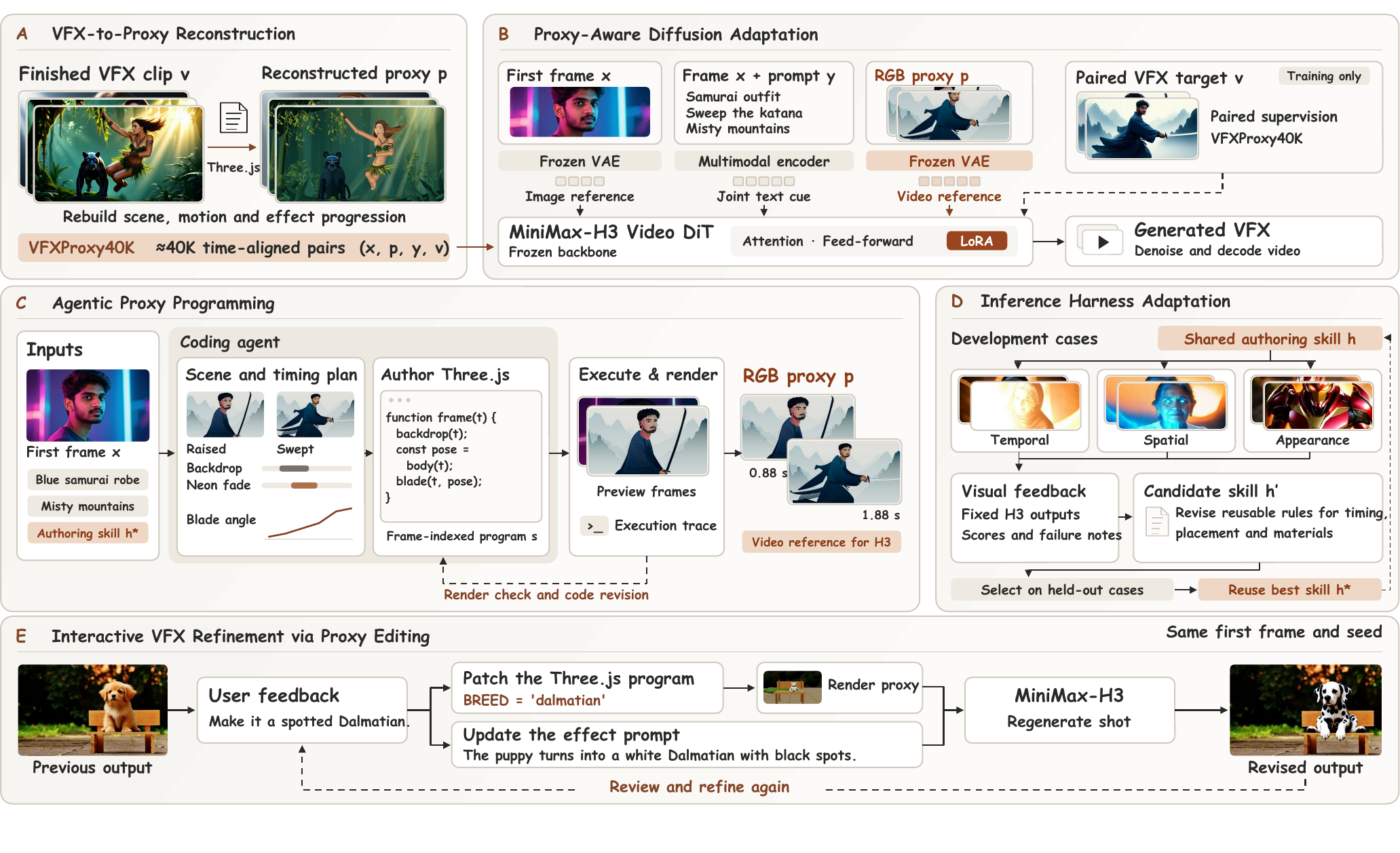}
  \caption{\textbf{CodeVFX pipeline.}
  (A) \textbf{VFX-to-Proxy Reconstruction} renders an executable scene reconstructed from a finished clip to obtain aligned proxy--target supervision.
  (B) \textbf{Proxy-Aware Diffusion Adaptation} uses those pairs to adapt MiniMax-H3 to the first frame, prompt, and RGB proxy conditions.
  (C) \textbf{Agentic Proxy Programming} stages a requested effect as a Three.js program and renders its proxy for inference. The blade-sweep input comes from an unofficial RefVFX reimplementation~\cite{refvfxdata}.
  (D) \textbf{Inference Harness Adaptation} adapts the harness once on development shots for reuse across requests.
  (E) \textbf{Interactive VFX Refinement via Proxy Editing} turns feedback on the current shot into a program patch and an updated prompt. The renderer produces a revised shot from the re-rendered proxy and updated prompt for the next round of review.}
  \label{fig:codevfx}
  \Description{Finished clips provide paired training data. At inference, a coding agent renders a proxy for diffusion synthesis. Two feedback paths update the reusable authoring skill or revise the current shot.}
\end{figure*}

Building upon this insight, we introduce \textbf{CodeVFX}, a novel framework for controllable and editable visual effects generation through programmable proxies (Fig.~\ref{fig:codevfx}). To bridge the visual gap between simplified procedural animations and realistic effects, we propose VFX-to-Proxy Reconstruction, which reconstructs executable Three.js scenes from existing VFX footage, yielding VFXProxy40K with approximately 40K temporally aligned proxy--target pairs. Through Proxy-Aware Diffusion Adaptation, we leverage this supervision to adapt MiniMax-H3 to follow proxy dynamics and appearance transitions while synthesizing realistic visual details. To automate effect orchestration, we develop Agentic Proxy Programming, which translates a first frame and natural language instructions into executable scene programs. We further introduce Inference Harness Adaptation (IHA), a lightweight strategy that refines reusable programming guidelines through rendered feedback on a small development set before inference. Finally, Interactive VFX Refinement via Proxy Editing enables artists to iteratively customize effects through natural language feedback by jointly updating the scene program and prompt while preserving prior creative decisions. Extensive experiments demonstrate that CodeVFX achieves superior fine-grained control across temporal, spatial, appearance, and mixed constraints, while enabling efficient multi-round editing with substantially reduced authoring effort.

Our main contributions are as follows.
\begin{itemize}
  \item We introduce \textbf{CodeVFX}, a novel framework that unifies controllable and editable visual effects generation through programmable proxies. By decoupling procedural effect orchestration from diffusion rendering, CodeVFX enables fine-grained control over temporal dynamics, spatial configurations, and visual appearance.
  \item We propose VFX-to-Proxy Reconstruction to recover executable programs from existing VFX footage, establishing VFXProxy40K with approximately 40K temporally aligned proxy--target pairs. Together with Proxy-Aware Diffusion Adaptation and Inference Harness Adaptation, our approach aligns the diffusion renderer and the coding agent through paired supervision and rendered feedback.
  \item We introduce an interactive VFX refinement paradigm that leverages persistent executable programs to support multi-round editing through natural language feedback. Extensive experiments demonstrate that CodeVFX achieves superior fine-grained controllability and enables efficient iterative customization while preserving previously established creative decisions.
\end{itemize}

\section{Related Work}
\label{sec:related}

\paragraph{Controllable video and visual effects generation.}
Diffusion models support controllable generation~\cite{zhang2024ssr,zhang2023controlnet,zhang2025easycontrol,ctrladapter,ctrlx,structurecontent,zhang2026intentedit,huang2025photodoodle}. VFX Creator controls placement and timing with masks and timestamps~\cite{vfxcreator}, while Omni-Effects combines spatial cues with a LoRA mixture~\cite{omnieffects}. VFXMaster uses in-context examples~\cite{vfxmaster} and EffectMaker uses multimodal reasoning~\cite{effectmaker}. EasyVFX separates motion and appearance by frequency for efficient synthesis~\cite{easyvfx}. TransPixeler models transparency~\cite{transpixeler}. RefVFX and Video-As-Prompt transfer effects from exemplars~\cite{refvfx,bian2025vap}. AutoVFX scripts physical simulations for video editing~\cite{autovfx}. Preserving prior creative decisions across successive edits remains challenging.

\paragraph{Executable proxies for video generation and editing.}
Generated code supports 3D modeling~\cite{threedgpt} and educational animation~\cite{code2video}. Video models can also follow rendered programs~\cite{gpt4motion,videocoder,videococo,codeworldmodel}. Code Video Model injects proxy guidance in early denoising steps without training~\cite{codevideomodel}. Other work studies how proxy design affects synthesis~\cite{proxyup,codadavinci,proxygenbench}. In concurrent work, CodeV~\cite{codev} uses appearance-neutral clay proxies for motion, camera, and scene control. ProxyEditor adapts MiniMax-H3 with edit-local proxies derived from source and target keyframes. At inference, it uses the source video, edit instruction, and optional references~\cite{proxyeditor}.

We reconstruct executable scenes from finished VFX shots and pair their RGB proxies with the original footage, providing temporally aligned supervision for effect timing, placement, and appearance.

\paragraph{Instruction and harness evolution.}
Prompt evolution and self-re\-finement improve instructions through feedback~\cite{fernando2023promptbreeder,guo2024evoprompt,madaan2023selfrefine}, and harness search extends this idea to agent workflows~\cite{adas,agentsquare,harnessrsi,harnessevolearning,trinity,modularrsi,videoweaver}. VideoRSI checks object and camera states during program execution to filter trajectories for rejection-sampling fine-tuning and to select harness revisions~\cite{videorsi}. Video-Coder uses downstream video rewards to train the coding agent~\cite{videocoder}, and VibeVideoAgent uses perceptual feedback to revise drafts~\cite{vibevideoagent}. Inference Harness Adaptation adapts the harness once before inference using rendered development shots, keeping both models fixed (Sec.~\ref{sec:method_evolution}).

\section{Method}
\label{sec:method}

\paragraph{Overview.}
Figure~\ref{fig:codevfx} illustrates the CodeVFX pipeline. We reconstruct proxies from finished VFX shots (Sec.~\ref{sec:method_producer}) and use the resulting pairs to adapt the diffusion renderer (Sec.~\ref{sec:method_consumer}). We then describe how a coding agent programs new proxies (Sec.~\ref{sec:method_interface}), how we adapt its harness before inference (Sec.~\ref{sec:method_evolution}), and how the agent edits the program and prompt across revisions (Sec.~\ref{sec:method_interactive}).

\subsection{VFX-to-Proxy Reconstruction}
\label{sec:method_producer}

\paragraph{Reconstructing executable scenes.}
Different scene configurations can produce similar images from a single viewpoint. To derive supervision from finished footage, we therefore reconstruct the visible progression of each effect without requiring the original scene files. Given a video $v$ and its description $y$, a coding agent builds an executable Three.js scene~\cite{threejs} that preserves the target, timing, and spatial extent of the effect while simplifying geometry and shading.

\paragraph{Spatial layout and effect dynamics.}
The agent uses timestamped frames to identify the onset and successive phases of the effect, refining transition times from the intervening footage. It places geometry relative to the subject and background landmarks, using depth ordering to reproduce occlusions. For a moving subject, local coordinates separate the subject's motion from the spread of the effect across its surface.

The agent interpolates motion between keyframes and animates deformation, color, and opacity. Coupled changes share a progress variable, while events with distinct durations follow separate tracks. The agent compares rendered previews with the source at corresponding times and revises the program to correct discrepancies in placement, timing, and motion.

\paragraph{Temporal alignment and paired supervision.}
We sample the reconstructed RGB proxy $p^{\mathrm{rec}}$ and source video $v$ at the same elapsed times. This preserves the correspondence between phases of the effect even when the two streams have different frame rates. Each tuple $(x,p^{\mathrm{rec}},y,v)$ associates the first frame $x$, proxy, and description with the finished shot $v$ as the target. VFXProxy40K contains 39,526 pairs, including 24,322 from an unofficial reimplementation of RefVFX~\cite{refvfxdata} and 15,204 from VAP-Data~\cite{bian2025vap}.

\subsection{Proxy-Aware Diffusion Adaptation}
\label{sec:method_consumer}

\paragraph{Learning from aligned pairs.}
We adapt MiniMax-H3 Ref2VA~\cite{minimaxh3} on VFXProxy40K using LoRA~\cite{hu2022lora}. For each tuple $(x,p^{\mathrm{rec}},y,v)$, we condition the model on the first frame $x$, the reconstructed proxy $p^{\mathrm{rec}}$, and the prompt $y$ to predict the original shot $v$. Temporal alignment lets the model associate changes in proxy geometry and color with the corresponding motion and appearance transitions in the shot, while the shot itself supplies supervision for texture, lighting, and other fine details.

\paragraph{Conditioning the diffusion renderer.}
We encode the first frame $x$ and the RGB proxy $p$ separately using a shared visual encoder $E$ and a patch tokenizer $P$. A multimodal encoder $Q$ jointly embeds the first frame and prompt:
\begin{equation}
c_x=P(E(x)),\quad c_p=P(E(p)),\quad c_y=Q(x,y).
\label{eq:proxy_conditions}
\end{equation}
The image tokens $c_x$ anchor subject identity and initial composition. The proxy tokens $c_p$ form a separate video reference block whose grid matches the target latent grid in space and time, guiding where, when, and how the effect unfolds. The joint embedding $c_y$ links the requested effect to the depicted subject and specifies appearance attributes that the simplified proxy may omit. At inference, an agent-authored proxy replaces $p^{\mathrm{rec}}$ in the same video reference block.

\begin{table*}[t]
\caption{\textbf{Quantitative comparison on the Standard and Controllable Open-VFX Benchmarks.} CodeVFX achieves the highest EOR and mean visual quality score (VQ) and leads all four control groups in CSR. Qwen4-35B-A3B judges EOR and CSR (\%) on 75 requests per benchmark. VQ, MQ, and TA are mean standardized VideoReward scores. Bold and underlining indicate the best and second-best scores.}
\label{tab:benchmark_results}
\centering
\normalsize
\setlength{\tabcolsep}{4.7pt}
\begin{tabular}{@{}l*{10}{r}@{}}
\toprule
 & \multicolumn{5}{c}{Standard Open-VFX Benchmark} & \multicolumn{5}{c}{Controllable Open-VFX Benchmark} \\
\cmidrule(lr){2-6}\cmidrule(l){7-11}
Method & EOR (\%) $\uparrow$ & VQ $\uparrow$ & MQ $\uparrow$ & TA $\uparrow$ & FVD $\downarrow$ & Temporal & Spatial & Appearance & Mixed & Overall \\
\midrule
Wan2.2-I2V-A14B & \underline{65.3} & $-0.3640$ & $-0.9647$ & \textbf{0.0003} & 1023.3 & \underline{40.0} & 26.7 & 73.3 & \underline{63.3} & 53.3 \\
VFX Creator & 28.0 & $-0.2741$ & $-0.9236$ & $-0.1481$ & \textbf{612.7} & 13.3 & 26.7 & 33.3 & 13.3 & 20.0 \\
Omni-Effects (text) & 54.7 & $-0.3422$ & $-1.0270$ & $-0.1050$ & 936.2 & 20.0 & 13.3 & 20.0 & 6.7 & 13.3 \\
Code Video Model & 64.0 & \underline{$-0.1603$} & \underline{$-0.9192$} & $-0.0140$ & 884.9 & \underline{40.0} & 46.7 & 73.3 & 43.3 & 49.3 \\
MiniMax-H3 Base Ref2VA & 60.0 & $-0.1793$ & $\mathbf{-0.9039}$ & $-0.1442$ & 890.6 & 33.3 & \underline{60.0} & \underline{80.0} & 50.0 & \underline{54.7} \\
\rowcolor{black!8}
\textbf{CodeVFX (ours)} & \textbf{84.0} & $\mathbf{-0.1486}$ & $-0.9689$ & \underline{$-0.0059$} & \underline{748.5} & \textbf{60.0} & \textbf{80.0} & \textbf{93.3} & \textbf{80.0} & \textbf{78.7} \\
\bottomrule
\end{tabular}
\end{table*}

\subsection{Agentic Proxy Programming}
\label{sec:method_interface}

Given the first frame $x$ and prompt $y$, a coding agent $A_h$ with authoring harness $h$ writes a Three.js program $s$. The graphics renderer $R$ produces an RGB proxy $p$ that guides the diffusion renderer $G_\theta$:
\begin{equation}
\begin{aligned}
s &= A_h(x,y), \qquad p = R(s;\rho),\\
\hat v &= G_\theta(x,p,y;\xi).
\end{aligned}
\label{eq:pipeline}
\end{equation}
Here $\rho$ specifies the resolution, frame count, and frame rate, and $\xi$ denotes the initial sampling noise.

\paragraph{Scene grounding and effect planning.}
The agent estimates object poses, relative positions, and camera framing from $x$. It identifies the target of each change and decomposes the instruction into events and their dependencies. For a contact-driven deformation, the point and time of contact determine where and when the object begins to deform.

\paragraph{Composing effect controls.}
We describe the editable state of $s$ as $(\mathcal G,\mathcal T,\mathcal M)$. Geometry and object bindings $\mathcal G$ anchor effects to image regions or moving subjects. Animation tracks $\mathcal T$ specify active intervals and keyframes, while material properties $\mathcal M$ govern color, emission, and opacity.

Binding a track in $\mathcal T$ to a target in $\mathcal G$ lets the agent animate its geometry or a property in $\mathcal M$. Tracks that share a clock can be retimed together while preserving their relative offsets. Independent tracks let the agent revise appearance without changing the target or its motion.

\paragraph{Visual verification.}
The diffusion renderer receives only the RGB rendering of the program, so occlusion or framing can obscure an otherwise correctly timed event. The agent checks the initial composition against $x$ and inspects key transitions for errors in target selection, onset, and progression before revising the program.

\subsection{Inference Harness Adaptation}
\label{sec:method_evolution}

Designing a proxy-authoring harness by hand is challenging because different effects require different geometric representations and timing patterns. Even a visually clear proxy can contain cues that the diffusion renderer fails to reproduce. We therefore adapt the harness once per coding model on a small development set before inference, keeping both models and the execution interface fixed.

\paragraph{Stage 1. Candidate generation.}
Starting from a handwritten harness $h_0$, we build a candidate pool $\mathcal H$. For each feedback request, a reviser compares the program, proxy, and final shot against the first frame and brief. It identifies where a cue first deviates from the request and turns recurring observations into reusable instructions, functions, examples, or checks. A parent can yield several proposals. We retain $h_0$ and all validated proposals.

\paragraph{Stage 2. Pairwise selection.}
On separate selection requests, we compare every pair of harnesses under matched conditions. We judge proxies and final videos separately, hiding version labels and reversing the presentation order. Let $Q_p$ and $Q_v$ denote their respective weighted mean preferences in $[0,1]$ (Appendix~\ref{sec:evolution_skill}). We assign 60\% to the final video to prioritize the quality and controllability of the delivered shot, and 40\% to the proxy to reward accurate staging of the requested effect. We select
\begin{equation}
\begin{aligned}
J(h)&=100\left[0.4Q_p(h)+0.6Q_v(h)\right],\\
h^\star&\in\arg\max_{h\in\mathcal H} J(h).
\end{aligned}
\label{eq:skill_selection}
\end{equation}
We reuse $h^\star$ unchanged for all subsequent requests. Only the shot program and brief change during interactive refinement.

\subsection{Interactive VFX Refinement via Proxy Editing}
\label{sec:method_interactive}

\paragraph{Persistent shot representation.}
A fundamental advantage of programmable proxies lies in their ability to preserve the underlying creative decisions throughout the generation process. Since effect timing, spatial configurations, and appearance attributes are explicitly encoded in an executable program, individual aspects of an effect can be directly accessed and modified. We leverage this property to support interactive VFX refinement through natural language feedback.

Specifically, after each generation round $k$, we retain the executable scene program $s_k$ and the cumulative textual prompt $y_k$ as a persistent representation of the shot. The program maintains the geometric structure, object bindings, animation trajectories, and material properties, while the prompt preserves semantic descriptions and visual details that may be difficult to express through simplified geometry. Together, these complementary representations provide a consistent foundation for subsequent revisions.

% Queue the full-width comparison for Main Results.
\begin{figure*}[t!]
  \centering
  \includegraphics[width=1\textwidth]{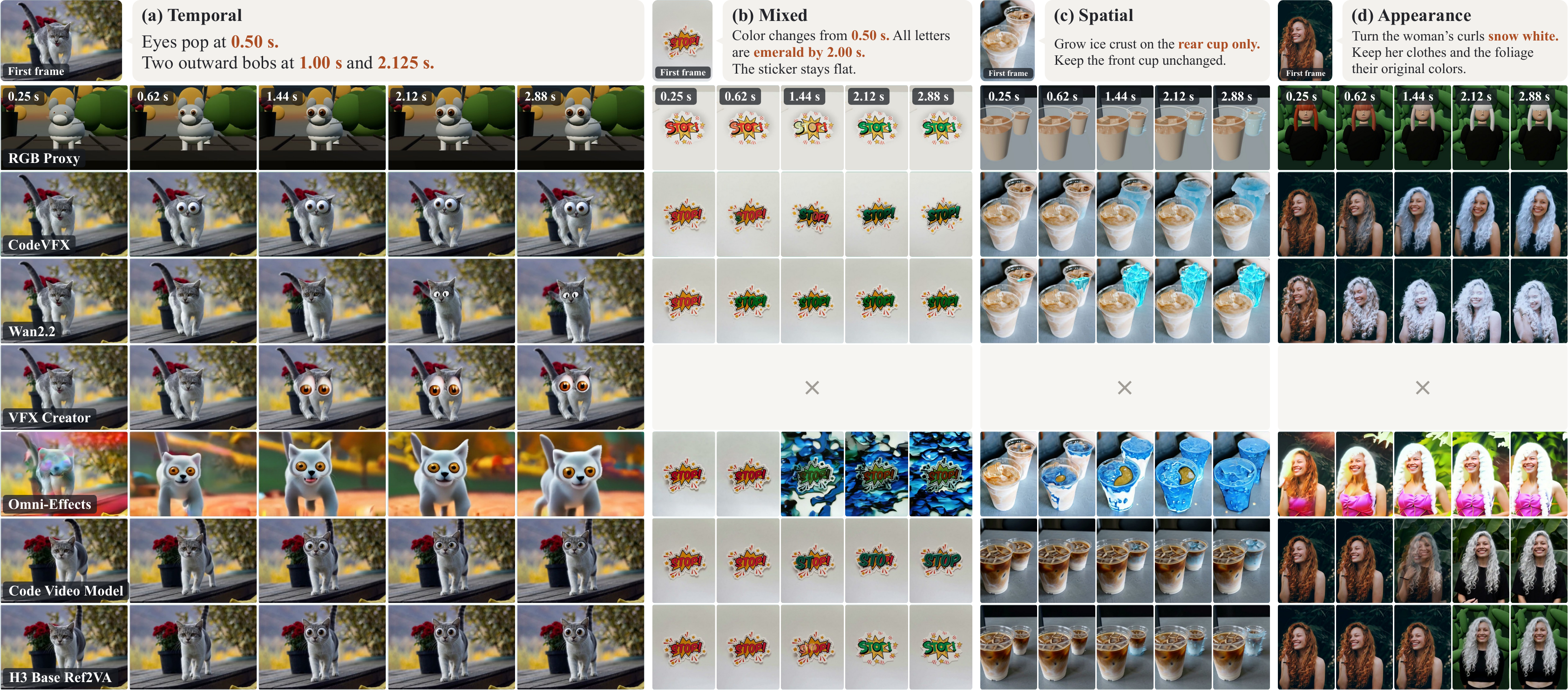}
  \caption{\textbf{Fine-grained control over visual effects.} Time-matched proxy and output frames illustrate (a) temporal control over effect onset, (b) mixed control over the timing and color of the lettering, (c) spatial control over ice formation on the rear cup, and (d) appearance control over hair color while preserving the surrounding foliage. Panel (a) uses a Controllable Open-VFX request. Panels (b)--(d) show additional effects on Open-VFX inputs. A gray $\times$ indicates that VFX Creator could not be evaluated on that request because no matching effect-specific LoRA was available.\ifshowsupplement\ See Appendix~\ref{sec:suppl_qual_prompts} for full prompts.\fi}
  \label{fig:benchmark_qualitative}
  \Description{Four grids compare eye protrusion, lettering color, ice growth on a cup, and hair color across the proxy, CodeVFX, and five baselines.}
\end{figure*}

\paragraph{Joint program and prompt editing.}
Given user feedback $\delta_k$ on the generated video $\hat v_k$, the coding agent interprets the requested modification in the context of the existing scene and jointly updates the program and textual prompt:
\begin{equation}
(s_{k+1},y_{k+1}) = A_h(x,s_k,y_k,\delta_k).
\label{eq:shot_edit}
\end{equation}
The agent identifies the program components associated with the requested change and selectively modifies their parameters or animation logic while reusing unaffected components. Meanwhile, it incorporates the new requirements into the cumulative prompt, replacing conflicting descriptions and retaining previously established constraints. This joint update maintains consistency between the structural guidance provided by the proxy and the semantic guidance provided by the prompt.

As illustrated in Fig.~\ref{fig:codevfx}(E), given the feedback “Make it a spotted Dalmatian,” the agent updates the \texttt{BREED} parameter to \texttt{'dalmatian'} and revises the prompt to describe a white coat with black spots. The existing transformation sequence, spatial placement, and camera configuration remain unchanged. Such localized modifications allow the agent to reuse previously authored scene components, substantially reducing the programming effort required for subsequent revisions.

\paragraph{Iterative preview and regeneration.}
The updated program is executed to produce a revised proxy $p_{k+1}=R(s_{k+1};\rho)$, which provides an intermediate preview for inspecting the requested modification and verifying the preservation of earlier constraints. The revised proxy and prompt are then jointly supplied to the diffusion renderer:
\begin{equation}
\hat v_{k+1}=G_\theta(x,p_{k+1},y_{k+1};\xi).
\label{eq:shot_render}
\end{equation}
We retain the original first frame and sampling noise across iterations to facilitate consistent comparisons between revisions. The updated program and prompt are carried forward to the next round, allowing users to progressively refine individual effect attributes through successive natural language instructions. By accumulating edits within a persistent executable representation, CodeVFX supports iterative customization while preserving previously established creative decisions.

% Queue full-width figures in order before the corresponding text.
\begin{figure*}[t!]
  \centering
  \includegraphics[width=1\textwidth]{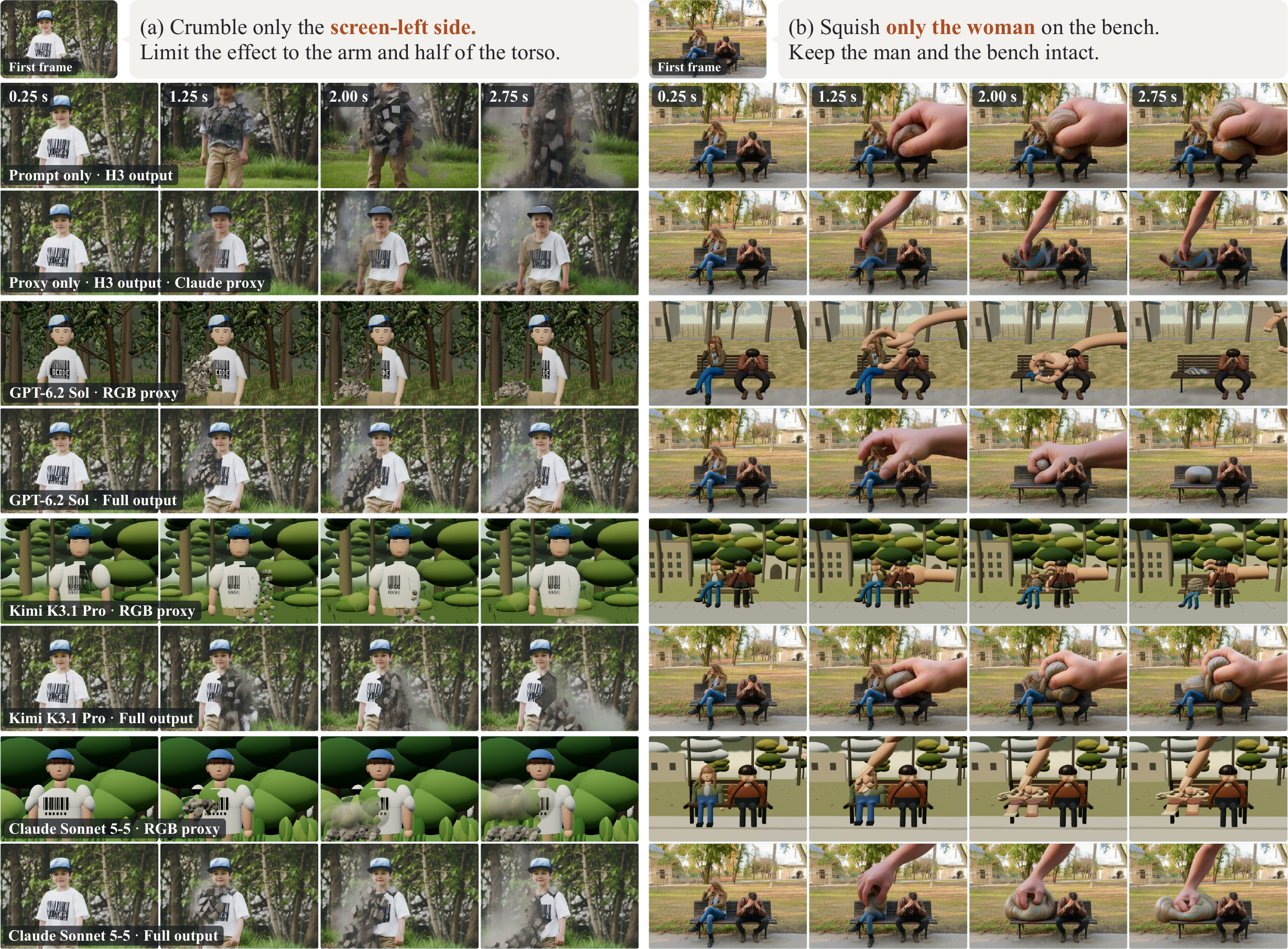}
  \caption{\textbf{V2V conditioning and coding-model ablations.} The first two rows isolate the prompt and proxy. The remaining rows pair each agent's proxy with the same renderer's output for (a) localized crumbling and (b) compression of the seated woman. Claude Sonnet 5-5 with joint conditioning serves as the full configuration.}
  \label{fig:control_ablation_examples}
  \Description{Time sequences show a partial crumbling effect and a person being squashed on a bench. The rows vary the conditioning and the coding model.}
\end{figure*}

\begin{figure*}[t]
  \centering
  \includegraphics[width=0.95\textwidth]{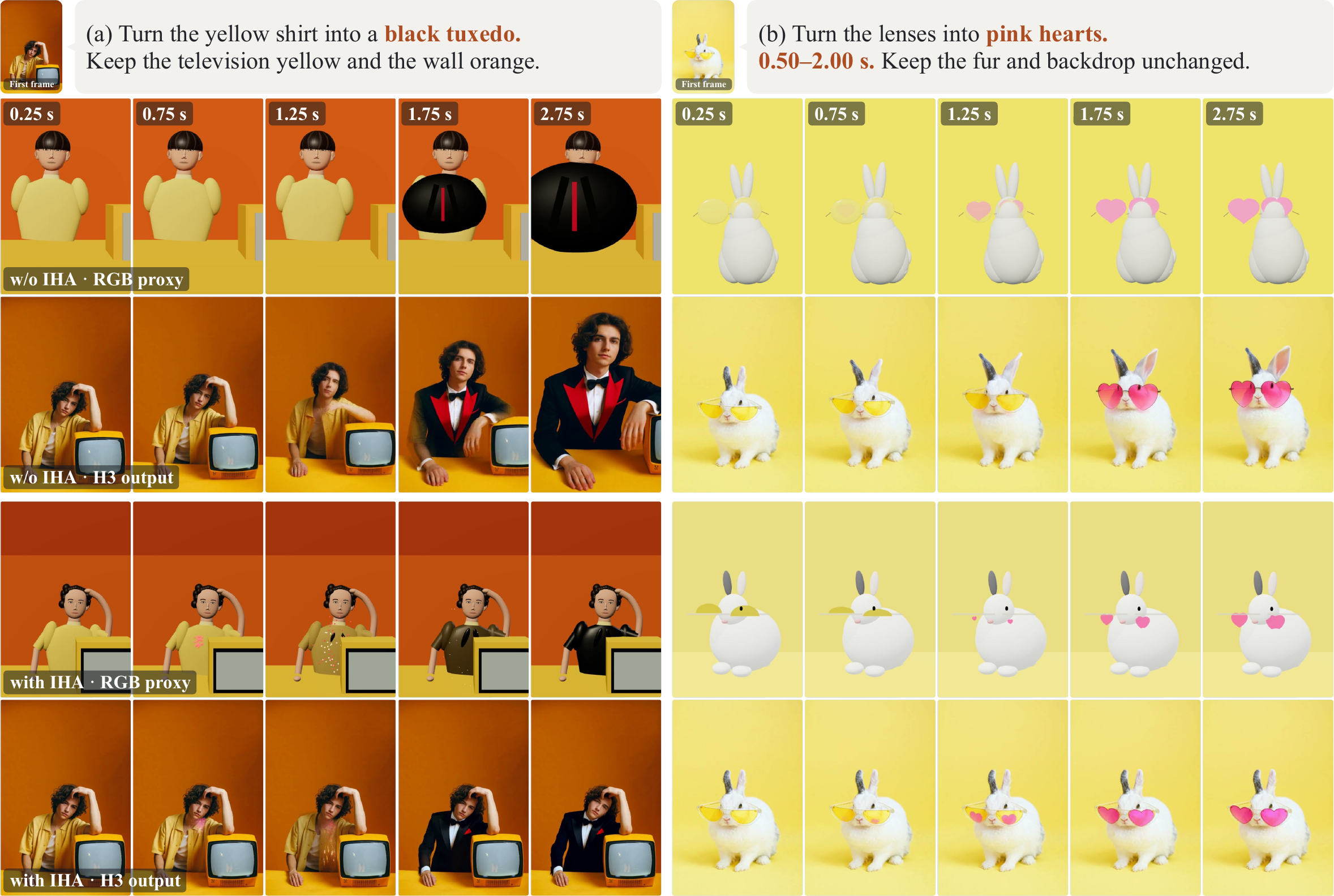}
  \caption{\textbf{Effect of Inference Harness Adaptation (IHA).} The adapted harness helps Claude Sonnet 5-5 encode (a) the original scene layout during the clothing change and (b) the timing of the lens color transition. Paired frames show both cues in the proxy and final shot. The minimal harness serves as the \emph{w/o IHA} baseline.}
  \label{fig:harness_evolution_ablation}
  \Description{Paired proxy and output rows compare two authoring skills for a tuxedo transformation and lens recoloring.}
\end{figure*}

\begin{figure*}[t!]
  \centering
  \includegraphics[width=1\textwidth]{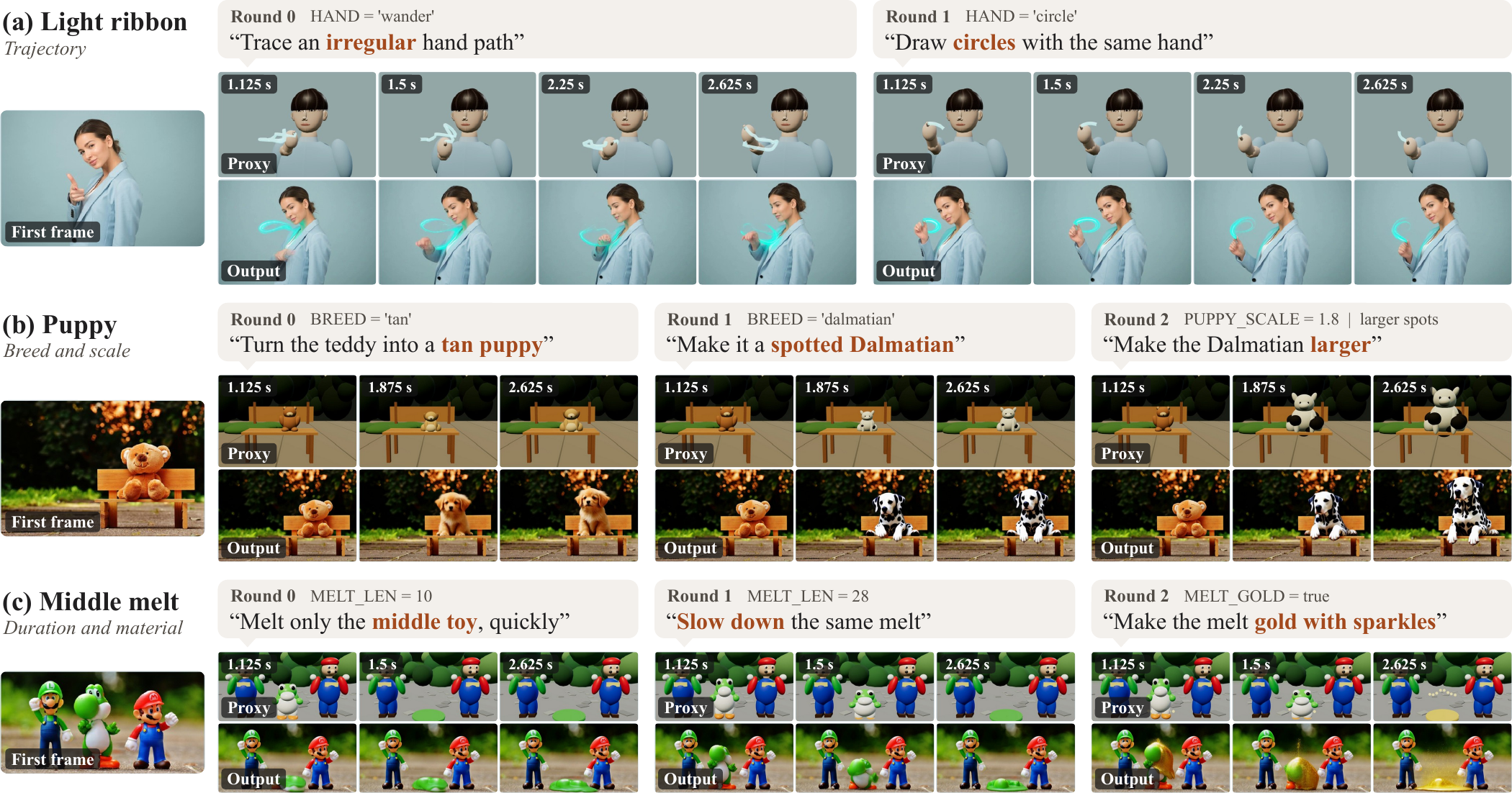}
  \caption{\textbf{Multi-round VFX refinement through program reuse.} Each revision updates the existing program and prompt while preserving earlier decisions. The ribbon follows the revised fingertip path in (a), the puppy retains its spots as it grows in (b), and the slower melt persists after the material turns gold in (c). Each round pairs the instruction and code change with time-matched proxy and output frames.}
  \label{fig:interactive_refinement}
  \Description{The rows trace successive edits to a light ribbon trajectory, puppy breed and size, and the duration and material of a melting toy.}
\end{figure*}

\section{Experiments}
\label{sec:experiments}

\subsection{Experimental Setup}
\label{sec:exp_setup}

\paragraph{Implementation Details.}
We freeze the pretrained MiniMax-H3 Ref2VA backbone~\cite{minimaxh3} and train LoRA adapters~\cite{hu2022lora} (rank 128, $\alpha=128$) in the query, key, value, and output projections of the attention layers and in the feed-forward layers. We train on VFXProxy40K using 39-frame clips at $832\times480$ and 16\,fps, with AdamW and a learning rate of $10^{-4}$ on 32 NVIDIA H200 GPUs. We use the checkpoint saved after 3,000 optimization steps. For the main experiments, we apply Inference Harness Adaptation once to adapt the authoring harness for Claude Sonnet 5-5 and reuse it across all requests. Given the first frame, prompt, and resulting proxy, MiniMax-H3 generates 56 frames in 20 denoising steps. We evaluate the first 49 frames at 16\,fps.

\paragraph{Benchmarks.}
We construct two benchmarks from the same 75 Open-VFX validation clips, with five clips per effect category across 15 categories~\cite{vfxcreator}. The \textbf{Standard Open-VFX Benchmark} evaluates whether a method produces the requested effect and assesses the visual quality of the resulting video. We pair each first frame with a caption describing how the effect unfolds in the official reference clip. The \textbf{Controllable Open-VFX Benchmark} evaluates whether a method can realize the same effect under explicit constraints. We rewrite each caption to specify when the effect occurs (onset or duration), where it applies (target object or region), or how it appears (color or material), preserving the first frame, scene, subjects, and effect category. The benchmark includes 15 prompts each for temporal, spatial, and appearance control, plus 30 mixed prompts combining two or three dimensions. Each method generates one video per prompt at the same resolution for a given case.

\paragraph{Metrics.}
For both benchmarks, Qwen4-35B-A3B~\cite{qwen4vl} evaluates effect occurrence and, where applicable, constraint satisfaction given the first frame, the full prompt, and all 49 generated frames, with method identities hidden.

On the \textbf{Standard Open-VFX Benchmark}, Effect Occurrence Rate (EOR) measures the percentage of videos in which the requested effect is clearly visible. We report mean standardized VideoReward scores~\cite{videoreward} for visual quality (VQ), motion quality (MQ), and text alignment (TA). We also compute Fr\'echet Video Distance (FVD)~\cite{fvd} between the generated and official reference videos over the same three-second window.

On the \textbf{Controllable Open-VFX Benchmark}, we define Constraint Satisfaction Rate (CSR) as the percentage of requests for which the generated video both exhibits the requested effect and satisfies all specified constraints:
\begin{equation}
\mathrm{CSR}=\frac{100}{N}\sum_{i=1}^{N} e_i \prod_{c\in\mathcal{C}_i} a_{ic}.
\label{eq:csr}
\end{equation}
For each of the $N$ requests, $e_i$ indicates whether the effect is visible, and $a_{ic}$ indicates whether the same video satisfies constraint $c$ in the requested set $\mathcal{C}_i$. Both indicators are binary. We report CSR over all 75 requests and separately for temporal, spatial, appearance, and mixed control.

\paragraph{Baselines.}
We compare with Wan2.2-I2V-A14B~\cite{wan22}, VFX Creator~\cite{vfxcreator}, and the text-conditioned version of Omni-Effects~\cite{omnieffects} using the same first frames and prompts. VFX Creator and Omni-Effects also receive their native category triggers, and VFX Creator uses the corresponding effect-specific LoRA. For the shared-proxy comparison, we provide Code Video Model~\cite{codevideomodel} and MiniMax-H3 Base Ref2VA~\cite{minimaxh3} with the same first frame, prompt, and CodeVFX-authored proxy.

\subsection{Main Results}
\label{sec:exp_main}

\subsubsection{Qualitative Comparison}
\label{sec:exp_qualitative}
CodeVFX controls when and where an effect unfolds and which visual attributes change (Fig.~\ref{fig:benchmark_qualitative}). In (a), the eyes protrude by 0.62\,s in both the proxy and the generated shot, ahead of Wan2.2 and VFX Creator. In (c), CodeVFX confines the ice to the rear cup despite its overlap with the foreground cup, which also accumulates ice in the Omni-Effects result. In (d), CodeVFX turns the curls white while preserving their shape and the surrounding foliage, whereas Wan2.2 extends the whitening beyond the hair. These controls can also be combined within a single shot. In (b), CodeVFX gradually turns the lettering emerald on the requested schedule while keeping the sticker flat and its background white.

\subsubsection{Quantitative Comparison}
\label{sec:exp_quantitative}

\paragraph{Standard Open-VFX Benchmark.}
CodeVFX achieves the highest EOR of 84.0\%, exceeding Wan2.2 by 18.7 percentage points (Table~\ref{tab:benchmark_results}). It also achieves the highest mean visual quality score and ranks second in text alignment and FVD. The shared-proxy comparison isolates the contribution of renderer adaptation. Given identical proxies, CodeVFX raises EOR from 60.0\% to 84.0\% and reduces FVD from 890.6 to 748.5 relative to MiniMax-H3 Base Ref2VA. These gains show that training on aligned proxy--target pairs helps the renderer translate simplified procedural animations into realistic visual effects while bringing the generated video distribution closer to the reference set.

\paragraph{Controllable Open-VFX Benchmark.}
CodeVFX leads all four control groups with an overall CSR of 78.7\%, exceeding the strongest baseline by 24.0 percentage points (Table~\ref{tab:benchmark_results}). Explicit event schedules give CodeVFX a 20-point advantage in temporal control, while binding appearance changes to specific objects yields 80.0\% spatial and 93.3\% appearance CSR. Encoding these attributes in a single program allows CodeVFX to coordinate multiple constraints within the same shot. CodeVFX satisfies all constraints in 80.0\% of mixed requests, compared with 50.0\% for MiniMax-H3 Base Ref2VA and 43.3\% for Code Video Model using identical proxies. The advantage of proxy-aware adaptation is largest on these mixed requests, where the renderer must follow several cues simultaneously.

\subsection{Ablations}
\label{sec:exp_ablations}

\paragraph{V2V Conditioning.}
The prompt specifies the effect, while the proxy defines its extent and timing. Combining both raises overall CSR to 78.7\%, compared with 57.3\% for \emph{Prompt only} and 24.0\% for \emph{Proxy only} (Table~\ref{tab:benchmark_ablations}). We retain the first frame in both ablations, replacing the proxy with a black guide or removing the renderer's text condition, respectively. Adding the proxy to the prompt doubles spatial CSR from 40.0\% to 80.0\%. In Fig.~\ref{fig:control_ablation_examples}(a), the prompt alone produces widespread crumbling, while the proxy alone indicates the affected side but induces little breakup. Joint conditioning concentrates the crumbling on the requested side of the body.

\begin{table}[t!]
\caption{\textbf{Ablations on the controllable benchmark.}
Values are success percentages. Coding models use full conditioning and their selected authoring skills. Bold and underlining mark the best and second-best values.}
\label{tab:benchmark_ablations}
\centering
\normalsize
\setlength{\tabcolsep}{3.9pt}
\begin{tabular}{@{}lrrrrr@{}}
\toprule
Setting & Overall & Temp. & Spatial & App. & Mixed \\
\midrule
\multicolumn{6}{@{}l@{}}{\textbf{Claude Sonnet 5-5 Ablations}} \\
Prompt only & 57.3 & 33.3 & 40.0 & 80.0 & 66.7 \\
Proxy only & 24.0 & 13.3 & 40.0 & 40.0 & 13.3 \\
w/o IHA & 65.3 & 40.0 & 53.3 & \underline{86.7} & 73.3 \\
\midrule
\multicolumn{6}{@{}l@{}}{\textbf{Coding Models}} \\
Kimi K3.1 Pro & 70.7 & 33.3 & \textbf{80.0} & \textbf{93.3} & 73.3 \\
GPT-6.2 Sol & \underline{76.0} & \underline{53.3} & \underline{73.3} & \underline{86.7} & \textbf{83.3} \\
\rowcolor{black!8}
Claude Sonnet 5-5 & \textbf{78.7} & \textbf{60.0} & \textbf{80.0} & \textbf{93.3} & \underline{80.0} \\
\bottomrule
\end{tabular}
\end{table}
\paragraph{Coding Model.}
CodeVFX outperforms the strongest external baseline (54.7\% CSR) with each of the three coding models, achieving overall CSR between 70.7\% and 78.7\% with a fixed renderer. Claude Sonnet 5-5 leads overall, while GPT-6.2 Sol achieves the highest mixed CSR (83.3\%). Temporal control varies most across agents, reflecting differences in how their programs schedule events. In Fig.~\ref{fig:control_ablation_examples}(b), each agent's choice of hand trajectory and contact point guides where and when the seated figure is compressed.

\paragraph{Inference Harness Adaptation.}
\label{sec:exp_rsi}
Adapting the harness once before inference raises overall CSR from 65.3\% to 78.7\% with Claude Sonnet 5-5 (Table~\ref{tab:benchmark_ablations}). We keep both the coding model and diffusion renderer frozen and reuse the same adapted harness across all 75 requests (Appendix~\ref{sec:supp_evolution}). The largest gains occur in spatial control (53.3\% to 80.0\%) and temporal control (40.0\% to 60.0\%). Figure~\ref{fig:harness_evolution_ablation} shows how improved staging in the proxy carries through to the final shot. In (a), the adapted harness preserves the subject's pose and the television's position as the shirt transforms into a tuxedo. In (b), the proxy introduces the pink tint earlier within the requested 0.5--2.0\,s interval. By 1.25\,s, the rendered lenses already show the transition, while they remain yellow with the minimal harness.

\subsection{Interactive VFX Refinement}
\label{sec:exp_interactive}

Reusing the scene program lets artists change individual attributes while preserving earlier edits and dependencies between objects. In Fig.~\ref{fig:interactive_refinement}(a), the ribbon follows the revised gesture because it remains attached to the fingertip. Enlarging the puppy in (b) preserves its Dalmatian coat, and adding a gold finish in (c) preserves the slower melt. Even with the prompt fixed, a single parameter controls the onset of disintegration or the position of a ring (Appendix~\ref{sec:ed_parameters}).

\paragraph{Multi-round control.}
The program specifies how the scene changes, while the cumulative prompt keeps the renderer aligned with the revised intent. Across 20 scripted sequences of three edits each, joint updates improve edit success by 30 percentage points over proxy-only updates under both judges. Relative to prompt-only updates, GPT-6.2 Sol and Qwen4-35B-A3B report gains of 40 and 25 points, respectively. They find that joint editing retains 97.4\% and 82.9\% of previously satisfied constraints that still apply (Appendix~\ref{sec:ed_round}).

\paragraph{Editing efficiency.}
Across 60 matched revisions, reusing the program reduces the median number of lines added or deleted per edit from 715 to 9 compared with reprogramming from scratch. Local edits preserve unaffected scene components and animation routines, reducing median proxy authoring and preview time by 76\% (264.2 to 63.5\,s) and median token use by 35\%. Both judges report similar rates of complete constraint satisfaction for the two strategies (Appendices~\ref{sec:ed_round} and~\ref{sec:ed_cost}).

\section{Conclusion}
\label{sec:conclusion}

We presented CodeVFX, a framework that separates procedural effect orchestration from diffusion rendering through programmable proxies. By reconstructing executable scenes from finished VFX shots, we built VFXProxy40K to teach the renderer to follow the timing, placement, and appearance of an effect while synthesizing fine visual detail. The same program that guides generation also records the artist's creative decisions. Across revisions, a coding agent translates natural language feedback into local changes to the program and prompt, reusing unaffected scene components and animation rules. Our experiments demonstrate improved fine-grained control and show that program reuse reduces editing effort while preserving earlier constraints. CodeVFX thus brings a central capability of procedural VFX to generative video creation by enabling artists to inspect an effect, revise individual attributes, and build on prior edits.
\clearpage
\bibliographystyle{ACM-Reference-Format}

\bibliography{main}

\begin{thebibliography}{50}

%%% except for \shownote{} and \showURL{}.  The latter does
%%% not use final punctuation, in order to avoid confusing it with
%%% the Web address.

\ifx \showCODEN    \undefined \def \showCODEN     #1{\unskip}     \fi
\ifx \showISBNx    \undefined \def \showISBNx     #1{\unskip}     \fi
\ifx \showISBNxiii \undefined \def \showISBNxiii  #1{\unskip}     \fi
\ifx \showISSN     \undefined \def \showISSN      #1{\unskip}     \fi
\ifx \showLCCN     \undefined \def \showLCCN      #1{\unskip}     \fi
\ifx \shownote     \undefined \def \shownote      #1{#1}          \fi
\ifx \showarticletitle \undefined \def \showarticletitle #1{#1}   \fi
\ifx \showURL      \undefined \def \showURL       {\relax}        \fi
% invisible to TeX
\providecommand\bibfield[2]{#2}
\providecommand\bibinfo[2]{#2}
\providecommand\natexlab[1]{#1}
\providecommand\showeprint[2][]{arXiv:#2}
\makeatletter
\@ifundefined{NAT@parse@date}{}{\let\NAT@parse@date@orig\NAT@parse@date}
\@ifundefined{NAT@parse@date}{}{\def\NAT@parse@date#1#2#3#4#5#6@@{\NAT@parse@date@orig#1#2#3#4#5#6@@\def\NAT@tempyear{0000}\def\NAT@tempexlab{{?}}\ifx\NAT@year\NAT@tempyear\ifx\NAT@exlab\NAT@tempexlab\def\NAT@date{[n.\,d.]}\else\edef\NAT@date{[n.\,d.]\NAT@exlab}\fi\fi}}
\makeatother

\bibitem[Bian et~al\mbox{.}(2026)]%
        {bian2025vap}
\bibfield{author}{\bibinfo{person}{Yuxuan Bian}, \bibinfo{person}{Xin Chen}, \bibinfo{person}{Zenan Li}, \bibinfo{person}{Tiancheng Zhi}, \bibinfo{person}{Shen Sang}, \bibinfo{person}{Linjie Luo}, {and} \bibinfo{person}{Qiang Xu}.} \bibinfo{year}{2026}\natexlab{}.
\newblock \showarticletitle{Video-as-prompt: Unified semantic control for video generation}. In \bibinfo{booktitle}{\emph{International Conference on Learning Representations}}, Vol.~\bibinfo{volume}{2026}. \bibinfo{pages}{114558--114583}.
\newblock


\bibitem[Blattmann et~al\mbox{.}(2023)]%
        {blattmann2023svd}
\bibfield{author}{\bibinfo{person}{Andreas Blattmann}, \bibinfo{person}{Tim Dockhorn}, \bibinfo{person}{Sumith Kulal}, \bibinfo{person}{Daniel Mendelevitch}, \bibinfo{person}{Maciej Kilian}, \bibinfo{person}{Dominik Lorenz}, \bibinfo{person}{Yam Levi}, \bibinfo{person}{Zion English}, \bibinfo{person}{Vikram Voleti}, \bibinfo{person}{Adam Letts}, {et~al\mbox{.}}} \bibinfo{year}{2023}\natexlab{}.
\newblock \showarticletitle{Stable video diffusion: Scaling latent video diffusion models to large datasets}.
\newblock \bibinfo{journal}{\emph{arXiv preprint arXiv:2311.15127}} (\bibinfo{year}{2023}).
\newblock


\bibitem[Chen et~al\mbox{.}(2026b)]%
        {videorsi}
\bibfield{author}{\bibinfo{person}{Cheng Chen}, \bibinfo{person}{Yi Tan}, \bibinfo{person}{Tianrun Chen}, \bibinfo{person}{Qi Guo}, \bibinfo{person}{Xinyao Liao}, \bibinfo{person}{Deyi Ji}, \bibinfo{person}{Qi Zhu}, \bibinfo{person}{Lanyun Zhu}, \bibinfo{person}{Keyu Wen}, \bibinfo{person}{Zhenshan Tan}, {et~al\mbox{.}}} \bibinfo{year}{2026}\natexlab{b}.
\newblock \showarticletitle{VideoRSI: Verifiable Self-Improvement for Code-to-Video Generation}.
\newblock \bibinfo{journal}{\emph{arXiv preprint arXiv:2611.38151}} (\bibinfo{year}{2026}).
\newblock


\bibitem[Chen et~al\mbox{.}(2026a)]%
        {codeworldmodel}
\bibfield{author}{\bibinfo{person}{Yiwen Chen}, \bibinfo{person}{Guosheng Lin}, {and} \bibinfo{person}{Chi Zhang}.} \bibinfo{year}{2026}\natexlab{a}.
\newblock \showarticletitle{Code world model: Coding agent as world brain}.
\newblock \bibinfo{journal}{\emph{arXiv preprint arXiv:2608.25927}} (\bibinfo{year}{2026}).
\newblock


\bibitem[Chen et~al\mbox{.}(2025)]%
        {code2video}
\bibfield{author}{\bibinfo{person}{Yanzhe Chen}, \bibinfo{person}{Kevin~Qinghong Lin}, {and} \bibinfo{person}{Mike~Zheng Shou}.} \bibinfo{year}{2025}\natexlab{}.
\newblock \showarticletitle{Code2video: A code-centric paradigm for educational video generation}.
\newblock \bibinfo{journal}{\emph{arXiv preprint arXiv:2510.01174}} (\bibinfo{year}{2025}).
\newblock


\bibitem[Esser et~al\mbox{.}(2023)]%
        {structurecontent}
\bibfield{author}{\bibinfo{person}{Patrick Esser}, \bibinfo{person}{Johnathan Chiu}, \bibinfo{person}{Parmida Atighehchian}, \bibinfo{person}{Jonathan Granskog}, {and} \bibinfo{person}{Anastasis Germanidis}.} \bibinfo{year}{2023}\natexlab{}.
\newblock \showarticletitle{Structure and content-guided video synthesis with diffusion models}. In \bibinfo{booktitle}{\emph{2023 IEEE/CVF International Conference on Computer Vision (ICCV)}}. IEEE, \bibinfo{pages}{7312--7322}.
\newblock


\bibitem[Fernando et~al\mbox{.}(2023)]%
        {fernando2023promptbreeder}
\bibfield{author}{\bibinfo{person}{Chrisantha Fernando}, \bibinfo{person}{Dylan Banarse}, \bibinfo{person}{Henryk Michalewski}, \bibinfo{person}{Simon Osindero}, {and} \bibinfo{person}{Tim Rockt{\"a}schel}.} \bibinfo{year}{2023}\natexlab{}.
\newblock \showarticletitle{Promptbreeder: Self-referential self-improvement via prompt evolution}.
\newblock \bibinfo{journal}{\emph{arXiv preprint arXiv:2309.16797}} (\bibinfo{year}{2023}).
\newblock


\bibitem[Gan et~al\mbox{.}(2026)]%
        {harnessevolearning}
\bibfield{author}{\bibinfo{person}{Zeyu Gan}, \bibinfo{person}{Zixuan Gong}, {and} \bibinfo{person}{Yong Liu}.} \bibinfo{year}{2026}\natexlab{}.
\newblock \showarticletitle{Harness evolution as learning: Approximation, generalization, and optimization limits of self-improving personal agents}.
\newblock \bibinfo{journal}{\emph{arXiv preprint arXiv:2609.36892}} (\bibinfo{year}{2026}).
\newblock


\bibitem[Guo et~al\mbox{.}(2024)]%
        {guo2024evoprompt}
\bibfield{author}{\bibinfo{person}{Qingyan Guo}, \bibinfo{person}{Rui Wang}, \bibinfo{person}{Junliang Guo}, \bibinfo{person}{Bei Li}, \bibinfo{person}{Kaitao Song}, \bibinfo{person}{Xu Tan}, \bibinfo{person}{Guoqing Liu}, \bibinfo{person}{Jiang Bian}, {and} \bibinfo{person}{Yujiu Yang}.} \bibinfo{year}{2024}\natexlab{}.
\newblock \showarticletitle{Connecting large language models with evolutionary algorithms yields powerful prompt optimizers}. In \bibinfo{booktitle}{\emph{International Conference on Learning Representations}}, Vol.~\bibinfo{volume}{2024}. \bibinfo{pages}{34133--34156}.
\newblock


\bibitem[Hsu et~al\mbox{.}(2025)]%
        {autovfx}
\bibfield{author}{\bibinfo{person}{Hao-Yu Hsu}, \bibinfo{person}{Chih-Hao Lin}, \bibinfo{person}{Albert~J Zhai}, \bibinfo{person}{Hongchi Xia}, {and} \bibinfo{person}{Shenlong Wang}.} \bibinfo{year}{2025}\natexlab{}.
\newblock \showarticletitle{Autovfx: Physically realistic video editing from natural language instructions}. In \bibinfo{booktitle}{\emph{2025 International Conference on 3D Vision (3DV)}}. IEEE, \bibinfo{pages}{769--780}.
\newblock


\bibitem[Hu et~al\mbox{.}(2021)]%
        {hu2022lora}
\bibfield{author}{\bibinfo{person}{Edward~J Hu}, \bibinfo{person}{Yelong Shen}, \bibinfo{person}{Phillip Wallis}, \bibinfo{person}{Zeyuan Allen-Zhu}, \bibinfo{person}{Yuanzhi Li}, \bibinfo{person}{Shean Wang}, \bibinfo{person}{Lu Wang}, {and} \bibinfo{person}{Weizhu Chen}.} \bibinfo{year}{2021}\natexlab{}.
\newblock \showarticletitle{Lora: Low-rank adaptation of large language models}.
\newblock \bibinfo{journal}{\emph{arXiv preprint arXiv:2106.09685}} (\bibinfo{year}{2021}).
\newblock


\bibitem[Hu et~al\mbox{.}(2025)]%
        {adas}
\bibfield{author}{\bibinfo{person}{Shengran Hu}, \bibinfo{person}{Cong Lu}, {and} \bibinfo{person}{Jeff Clune}.} \bibinfo{year}{2025}\natexlab{}.
\newblock \showarticletitle{Automated design of agentic systems}. In \bibinfo{booktitle}{\emph{International Conference on Learning Representations}}, Vol.~\bibinfo{volume}{2025}. \bibinfo{pages}{21344--21377}.
\newblock


\bibitem[Huang et~al\mbox{.}(2025)]%
        {huang2025photodoodle}
\bibfield{author}{\bibinfo{person}{Shijie Huang}, \bibinfo{person}{Yiren Song}, \bibinfo{person}{Yuxuan Zhang}, \bibinfo{person}{Hailong Guo}, \bibinfo{person}{Xueyin Wang}, \bibinfo{person}{Mike~Zheng Shou}, {and} \bibinfo{person}{Jiaming Liu}.} \bibinfo{year}{2025}\natexlab{}.
\newblock \showarticletitle{Photodoodle: Learning artistic image editing from few-shot pairwise data}.
\newblock \bibinfo{journal}{\emph{arXiv preprint arXiv:2502.14397}} (\bibinfo{year}{2025}).
\newblock


\bibitem[Ji et~al\mbox{.}(2026a)]%
        {codev}
\bibfield{author}{\bibinfo{person}{Longbin Ji}, \bibinfo{person}{Wenxue Li}, \bibinfo{person}{Kaifei Wang}, \bibinfo{person}{Yujia Zhang}, \bibinfo{person}{Jiaqi Xu}, \bibinfo{person}{Songlian Li}, \bibinfo{person}{Xiaodi Li}, \bibinfo{person}{Le Wang}, \bibinfo{person}{Quande Liu}, {and} \bibinfo{person}{Xi Chen}.} \bibinfo{year}{2026}\natexlab{a}.
\newblock \showarticletitle{CodeV: Taming Video Generation via Agentic Coding}.
\newblock \bibinfo{journal}{\emph{arXiv preprint arXiv:2612.07890}} (\bibinfo{year}{2026}).
\newblock


\bibitem[Ji et~al\mbox{.}(2026b)]%
        {codadavinci}
\bibfield{author}{\bibinfo{person}{Yiyan Ji}, \bibinfo{person}{Qixun Wang}, \bibinfo{person}{Yang Shi}, \bibinfo{person}{Zhuoran Zhang}, \bibinfo{person}{Yifan Xu}, \bibinfo{person}{Tengfei Liu}, \bibinfo{person}{Yuqi Tang}, \bibinfo{person}{Xiaohan Zhang}, \bibinfo{person}{Shujie Li}, \bibinfo{person}{Jiafu Tang}, {et~al\mbox{.}}} \bibinfo{year}{2026}\natexlab{b}.
\newblock \showarticletitle{Coda-DaVinci: Reimagining Video Generation with Code2Video}.
\newblock \bibinfo{journal}{\emph{arXiv preprint arXiv:2611.26595}} (\bibinfo{year}{2026}).
\newblock


\bibitem[Jones(2026)]%
        {refvfxdata}
\bibfield{author}{\bibinfo{person}{Maxwell Jones}.} \bibinfo{year}{2026}\natexlab{}.
\newblock \bibinfo{title}{{RefVFX} Dataset: An Unofficial Reimplementation}.
\newblock \bibinfo{howpublished}{\url{https://huggingface.co/datasets/maxwelljones14/refVFX_dataset}}.
\newblock
\newblock
\shownote{Data card}.


\bibitem[Jones et~al\mbox{.}(2026)]%
        {refvfx}
\bibfield{author}{\bibinfo{person}{Maxwell Jones}, \bibinfo{person}{Rameen Abdal}, \bibinfo{person}{Or Patashnik}, \bibinfo{person}{Ruslan Salakhutdinov}, \bibinfo{person}{Sergey Tulyakov}, \bibinfo{person}{Jun-Yan Zhu}, {and} \bibinfo{person}{Kuan-Chieh~Jackson Wang}.} \bibinfo{year}{2026}\natexlab{}.
\newblock \showarticletitle{Tuning-free visual effect transfer across videos}. In \bibinfo{booktitle}{\emph{European Conference on Computer Vision}}. Springer, \bibinfo{pages}{654--674}.
\newblock


\bibitem[Lee et~al\mbox{.}(2026)]%
        {harnessrsi}
\bibfield{author}{\bibinfo{person}{Hyunin Lee}, \bibinfo{person}{Jinglue Xu}, \bibinfo{person}{Jeffrey Seely}, \bibinfo{person}{Donghyun Lee}, \bibinfo{person}{Matei Zaharia}, {and} \bibinfo{person}{Yujin Tang}.} \bibinfo{year}{2026}\natexlab{}.
\newblock \bibinfo{title}{Recursive Harness Self-Improvement}.
\newblock
\showeprint[arxiv]{2607.15524}~[cs.LG]
\urldef\tempurl%
\url{https://arxiv.org/abs/2607.15524}
\showURL{%
\tempurl}


\bibitem[Li et~al\mbox{.}(2026b)]%
        {vfxmaster}
\bibfield{author}{\bibinfo{person}{Baolu Li}, \bibinfo{person}{Yiming Zhang}, \bibinfo{person}{Qinghe Wang}, \bibinfo{person}{Liqian Ma}, \bibinfo{person}{Xiaoyu Shi}, \bibinfo{person}{Xintao Wang}, \bibinfo{person}{Pengfei Wan}, \bibinfo{person}{Zhenfei Yin}, \bibinfo{person}{Yunzhi Zhuge}, \bibinfo{person}{Huchuan Lu}, {et~al\mbox{.}}} \bibinfo{year}{2026}\natexlab{b}.
\newblock \showarticletitle{Vfxmaster: Unlocking dynamic visual effect generation via in-context learning}. In \bibinfo{booktitle}{\emph{Proceedings of the Special Interest Group on Computer Graphics and Interactive Techniques Conference Conference Papers}}. \bibinfo{pages}{1--9}.
\newblock


\bibitem[Li et~al\mbox{.}(2026a)]%
        {videococo}
\bibfield{author}{\bibinfo{person}{Haodong Li}, \bibinfo{person}{Tianfei Ren}, \bibinfo{person}{Xiaoxiao Ma}, \bibinfo{person}{Chunmei Qing}, \bibinfo{person}{Zhen Fang}, \bibinfo{person}{Sipeng He}, \bibinfo{person}{Ziyu Guo}, \bibinfo{person}{Haoyu Wu}, \bibinfo{person}{Juanxi Tian}, \bibinfo{person}{Yihang Zou}, {et~al\mbox{.}}} \bibinfo{year}{2026}\natexlab{a}.
\newblock \showarticletitle{Videococo: Code-as-cot for physically-consistent video generation via an agentic dual-engine system}.
\newblock \bibinfo{journal}{\emph{arXiv preprint arXiv:2607.27380}} (\bibinfo{year}{2026}).
\newblock


\bibitem[Liang et~al\mbox{.}(2026)]%
        {codevideomodel}
\bibfield{author}{\bibinfo{person}{Zhiyang Liang}, \bibinfo{person}{Jiawei Zhang}, \bibinfo{person}{Guocheng Qian}, \bibinfo{person}{Dongdong Chen}, {and} \bibinfo{person}{Ziyu Wan}.} \bibinfo{year}{2026}\natexlab{}.
\newblock \bibinfo{title}{Code Video Model}.
\newblock
\href{https://doi.org/10.13140/RG.2.2.34014.80961}{doi:\nolinkurl{10.13140/RG.2.2.34014.80961}}
\newblock
\shownote{Preprint}.


\bibitem[Lin et~al\mbox{.}(2025)]%
        {ctrladapter}
\bibfield{author}{\bibinfo{person}{Han Lin}, \bibinfo{person}{Jaemin Cho}, \bibinfo{person}{Abhay Zala}, {and} \bibinfo{person}{Mohit Bansal}.} \bibinfo{year}{2025}\natexlab{}.
\newblock \showarticletitle{Ctrl-adapter: An efficient and versatile framework for adapting diverse controls to any diffusion model}. In \bibinfo{booktitle}{\emph{International Conference on Learning Representations}}, Vol.~\bibinfo{volume}{2025}. \bibinfo{pages}{101103--101147}.
\newblock


\bibitem[Lin et~al\mbox{.}(2024)]%
        {ctrlx}
\bibfield{author}{\bibinfo{person}{Kuan~Heng Lin}, \bibinfo{person}{Sicheng Mo}, \bibinfo{person}{Ben Klingher}, \bibinfo{person}{Fangzhou Mu}, {and} \bibinfo{person}{Bolei Zhou}.} \bibinfo{year}{2024}\natexlab{}.
\newblock \showarticletitle{Ctrl-x: Controlling structure and appearance for text-to-image generation without guidance}.
\newblock \bibinfo{journal}{\emph{Advances in Neural Information Processing Systems}}  \bibinfo{volume}{37} (\bibinfo{year}{2024}), \bibinfo{pages}{128911--128939}.
\newblock


\bibitem[Liu et~al\mbox{.}(2026)]%
        {videoreward}
\bibfield{author}{\bibinfo{person}{Jie Liu}, \bibinfo{person}{Gongye Liu}, \bibinfo{person}{Jiajun Liang}, \bibinfo{person}{Ziyang Yuan}, \bibinfo{person}{Xiaokun Liu}, \bibinfo{person}{Mingwu Zheng}, \bibinfo{person}{Xiele Wu}, \bibinfo{person}{Qiulin Wang}, \bibinfo{person}{Menghan Xia}, \bibinfo{person}{Xintao Wang}, {et~al\mbox{.}}} \bibinfo{year}{2026}\natexlab{}.
\newblock \showarticletitle{Improving video generation with human feedback}.
\newblock \bibinfo{journal}{\emph{Advances in Neural Information Processing Systems}}  \bibinfo{volume}{38} (\bibinfo{year}{2026}), \bibinfo{pages}{82155--82192}.
\newblock


\bibitem[Liu et~al\mbox{.}(2025)]%
        {vfxcreator}
\bibfield{author}{\bibinfo{person}{Xinyu Liu}, \bibinfo{person}{Ailing Zeng}, \bibinfo{person}{Wei Xue}, \bibinfo{person}{Harry Yang}, \bibinfo{person}{Wenhan Luo}, \bibinfo{person}{Qifeng Liu}, {and} \bibinfo{person}{Yike Guo}.} \bibinfo{year}{2025}\natexlab{}.
\newblock \showarticletitle{Vfx creator: Animated visual effect generation with controllable diffusion transformer}.
\newblock \bibinfo{journal}{\emph{arXiv preprint arXiv:2502.05979}} (\bibinfo{year}{2025}).
\newblock


\bibitem[Lv et~al\mbox{.}(2024)]%
        {gpt4motion}
\bibfield{author}{\bibinfo{person}{Jiaxi Lv}, \bibinfo{person}{Yi Huang}, \bibinfo{person}{Mingfu Yan}, \bibinfo{person}{Jiancheng Huang}, \bibinfo{person}{Jianzhuang Liu}, \bibinfo{person}{Yifan Liu}, \bibinfo{person}{Yafei Wen}, \bibinfo{person}{Xiaoxin Chen}, {and} \bibinfo{person}{Shifeng Chen}.} \bibinfo{year}{2024}\natexlab{}.
\newblock \showarticletitle{Gpt4motion: Scripting physical motions in text-to-video generation via blender-oriented gpt planning}. In \bibinfo{booktitle}{\emph{2024 IEEE/CVF Conference on Computer Vision and Pattern Recognition Workshops (CVPRW)}}. IEEE, \bibinfo{pages}{1430--1440}.
\newblock


\bibitem[Ma et~al\mbox{.}(2026)]%
        {easyvfx}
\bibfield{author}{\bibinfo{person}{Yue Ma}, \bibinfo{person}{Xu Ye}, \bibinfo{person}{Qinghe Wang}, \bibinfo{person}{Yucheng Wang}, \bibinfo{person}{Hongyu Liu}, \bibinfo{person}{Yinhan Zhang}, \bibinfo{person}{Xinyu Wang}, \bibinfo{person}{Yuanpeng Chen}, \bibinfo{person}{Shanhui Mo}, \bibinfo{person}{Paul Liang}, {et~al\mbox{.}}} \bibinfo{year}{2026}\natexlab{}.
\newblock \showarticletitle{Easyvfx: frequency-driven decoupling for resource-efficient VFX generation}. In \bibinfo{booktitle}{\emph{Proceedings of the Special Interest Group on Computer Graphics and Interactive Techniques Conference Conference Papers}}. \bibinfo{pages}{1--11}.
\newblock


\bibitem[Madaan et~al\mbox{.}(2023)]%
        {madaan2023selfrefine}
\bibfield{author}{\bibinfo{person}{Aman Madaan}, \bibinfo{person}{Niket Tandon}, \bibinfo{person}{Prakhar Gupta}, \bibinfo{person}{Skyler Hallinan}, \bibinfo{person}{Luyu Gao}, \bibinfo{person}{Sarah Wiegreffe}, \bibinfo{person}{Uri Alon}, \bibinfo{person}{Nouha Dziri}, \bibinfo{person}{Shrimai Prabhumoye}, \bibinfo{person}{Yiming Yang}, {et~al\mbox{.}}} \bibinfo{year}{2023}\natexlab{}.
\newblock \showarticletitle{Self-refine: Iterative refinement with self-feedback}.
\newblock \bibinfo{journal}{\emph{Advances in neural information processing systems}}  \bibinfo{volume}{36} (\bibinfo{year}{2023}), \bibinfo{pages}{46534--46594}.
\newblock


\bibitem[Mao et~al\mbox{.}(2026)]%
        {omnieffects}
\bibfield{author}{\bibinfo{person}{Fangyuan Mao}, \bibinfo{person}{Aiming Hao}, \bibinfo{person}{Jintao Chen}, \bibinfo{person}{Dongxia Liu}, \bibinfo{person}{Xiaokun Feng}, \bibinfo{person}{Jiashu Zhu}, \bibinfo{person}{Meiqi Wu}, \bibinfo{person}{Chubin Chen}, \bibinfo{person}{Jiahong Wu}, {and} \bibinfo{person}{Xiangxiang Chu}.} \bibinfo{year}{2026}\natexlab{}.
\newblock \showarticletitle{Omni-effects: Unified and spatially-controllable visual effects generation}. In \bibinfo{booktitle}{\emph{Proceedings of the AAAI Conference on Artificial Intelligence}}, Vol.~\bibinfo{volume}{40}. \bibinfo{pages}{7927--7935}.
\newblock


\bibitem[{MiniMax AI}(2026)]%
        {minimaxh3}
\bibfield{author}{\bibinfo{person}{{MiniMax AI}}.} \bibinfo{year}{2026}\natexlab{}.
\newblock \bibinfo{title}{{MiniMax H3}}.
\newblock \bibinfo{howpublished}{\url{https://huggingface.co/MiniMaxAI/MiniMax-H3}}.
\newblock
\newblock
\shownote{Model card}.


\bibitem[{Qwen Team}(2026)]%
        {qwen4vl}
\bibfield{author}{\bibinfo{person}{{Qwen Team}}.} \bibinfo{year}{2026}\natexlab{}.
\newblock \bibinfo{title}{{Qwen4-35B-A3B}}.
\newblock \bibinfo{howpublished}{\url{https://huggingface.co/Qwen/Qwen4-35B-A3B}}.
\newblock
\newblock
\shownote{Model card}.


\bibitem[Shang et~al\mbox{.}(2025)]%
        {agentsquare}
\bibfield{author}{\bibinfo{person}{Yu Shang}, \bibinfo{person}{Yu Li}, \bibinfo{person}{Keyu Zhao}, \bibinfo{person}{Likai Ma}, \bibinfo{person}{Jiahe Liu}, \bibinfo{person}{Fengli Xu}, {and} \bibinfo{person}{Yong Li}.} \bibinfo{year}{2025}\natexlab{}.
\newblock \showarticletitle{Agentsquare: Automatic llm agent search in modular design space}. In \bibinfo{booktitle}{\emph{International Conference on Learning Representations}}, Vol.~\bibinfo{volume}{2025}. \bibinfo{pages}{3841--3865}.
\newblock


\bibitem[Sun et~al\mbox{.}(2025)]%
        {threedgpt}
\bibfield{author}{\bibinfo{person}{Chunyi Sun}, \bibinfo{person}{Junlin Han}, \bibinfo{person}{Weijian Deng}, \bibinfo{person}{Xinlong Wang}, \bibinfo{person}{Zishan Qin}, {and} \bibinfo{person}{Stephen Gould}.} \bibinfo{year}{2025}\natexlab{}.
\newblock \showarticletitle{3d-gpt: Procedural 3d modeling with large language models}. In \bibinfo{booktitle}{\emph{2025 International Conference on 3D Vision (3DV)}}. IEEE, \bibinfo{pages}{1253--1263}.
\newblock


\bibitem[Tang et~al\mbox{.}(2026b)]%
        {trinity}
\bibfield{author}{\bibinfo{person}{Weidong Tang}, \bibinfo{person}{Ruiheng Wang}, \bibinfo{person}{Jingxuan Zhang}, \bibinfo{person}{Hexin Wang}, \bibinfo{person}{Haoyuan Chen}, \bibinfo{person}{Zhengfeiyang Zhang}, \bibinfo{person}{Yixing Ma}, \bibinfo{person}{Zichen Jiang}, \bibinfo{person}{Ziyu Guo}, \bibinfo{person}{Haodong Li}, {et~al\mbox{.}}} \bibinfo{year}{2026}\natexlab{b}.
\newblock \showarticletitle{The trinity: Capability-driven recursive self-improvement for multimodal agents}.
\newblock \bibinfo{journal}{\emph{arXiv preprint arXiv:2610.36077}} (\bibinfo{year}{2026}).
\newblock


\bibitem[Tang et~al\mbox{.}(2026a)]%
        {proxygenbench}
\bibfield{author}{\bibinfo{person}{Zhenchen Tang}, \bibinfo{person}{Haolin Lu}, \bibinfo{person}{Songlin Yang}, \bibinfo{person}{Xiaotong Zhao}, \bibinfo{person}{Ran Zhang}, \bibinfo{person}{Bo Peng}, \bibinfo{person}{Shuai Li}, \bibinfo{person}{Haotian Fan}, \bibinfo{person}{Haobin Zhong}, \bibinfo{person}{Yanni Zhang}, {et~al\mbox{.}}} \bibinfo{year}{2026}\natexlab{a}.
\newblock \showarticletitle{ProxyGenBench: Benchmarking Proxy-Guided Video Generation}.
\newblock \bibinfo{journal}{\emph{arXiv preprint arXiv:2611.34457}} (\bibinfo{year}{2026}).
\newblock


\bibitem[{three.js contributors}(2025)]%
        {threejs}
\bibfield{author}{\bibinfo{person}{{three.js contributors}}.} \bibinfo{year}{2025}\natexlab{}.
\newblock \bibinfo{title}{{Three.js}: {JavaScript} {3D} Library, Release r180}.
\newblock \bibinfo{howpublished}{\url{https://github.com/mrdoob/three.js/releases/tag/r180}}.
\newblock


\bibitem[Unterthiner et~al\mbox{.}(2018)]%
        {fvd}
\bibfield{author}{\bibinfo{person}{Thomas Unterthiner}, \bibinfo{person}{Sjoerd Van~Steenkiste}, \bibinfo{person}{Karol Kurach}, \bibinfo{person}{Raphael Marinier}, \bibinfo{person}{Marcin Michalski}, {and} \bibinfo{person}{Sylvain Gelly}.} \bibinfo{year}{2018}\natexlab{}.
\newblock \showarticletitle{Towards accurate generative models of video: A new metric \& challenges}.
\newblock \bibinfo{journal}{\emph{arXiv preprint arXiv:1812.01717}} (\bibinfo{year}{2018}).
\newblock


\bibitem[{Wan Team}(2025)]%
        {wan22}
\bibfield{author}{\bibinfo{person}{{Wan Team}}.} \bibinfo{year}{2025}\natexlab{}.
\newblock \bibinfo{title}{{Wan2.2-I2V-A14B}}.
\newblock \bibinfo{howpublished}{\url{https://github.com/Wan-Video/Wan2.2}}.
\newblock


\bibitem[Wang et~al\mbox{.}(2026)]%
        {videocoder}
\bibfield{author}{\bibinfo{person}{Chaoyang Wang}, \bibinfo{person}{Sicheng Gao}, \bibinfo{person}{Junan Hu}, \bibinfo{person}{Kunyang Li}, \bibinfo{person}{Dongyang Chen}, \bibinfo{person}{Yiyang Zhou}, \bibinfo{person}{Huaxiu Yao}, \bibinfo{person}{Yong~Jae Lee}, \bibinfo{person}{Radu Timofte}, {and} \bibinfo{person}{Yuzhang Shang}.} \bibinfo{year}{2026}\natexlab{}.
\newblock \showarticletitle{Video-Coder: Reinforcing agentic coding for video generation}.
\newblock \bibinfo{journal}{\emph{arXiv preprint arXiv:2611.09894}} (\bibinfo{year}{2026}).
\newblock


\bibitem[Wang et~al\mbox{.}(2025)]%
        {transpixeler}
\bibfield{author}{\bibinfo{person}{Luozhou Wang}, \bibinfo{person}{Yijun Li}, \bibinfo{person}{Zhifei Chen}, \bibinfo{person}{Jui-Hsien Wang}, \bibinfo{person}{Zhifei Zhang}, \bibinfo{person}{He Zhang}, \bibinfo{person}{Zhe Lin}, {and} \bibinfo{person}{Ying-Cong Chen}.} \bibinfo{year}{2025}\natexlab{}.
\newblock \showarticletitle{Transpixeler: Advancing text-to-video generation with transparency}. In \bibinfo{booktitle}{\emph{2025 IEEE/CVF Conference on Computer Vision and Pattern Recognition (CVPR)}}. IEEE, \bibinfo{pages}{18229--18239}.
\newblock


\bibitem[Wei et~al\mbox{.}(2026)]%
        {videoweaver}
\bibfield{author}{\bibinfo{person}{Jianhui Wei}, \bibinfo{person}{Yan Zhang}, \bibinfo{person}{Jie Tan}, \bibinfo{person}{Hengchuan Zhu}, \bibinfo{person}{Xiaotian Zhang}, \bibinfo{person}{Ziyi Chen}, \bibinfo{person}{Daoan Zhang}, \bibinfo{person}{Wei Xu}, \bibinfo{person}{Yeying Jin}, {and} \bibinfo{person}{Zuozhu Liu}.} \bibinfo{year}{2026}\natexlab{}.
\newblock \showarticletitle{Videoweaver: Evaluating and evolving skills for agentic long video generation}.
\newblock \bibinfo{journal}{\emph{arXiv preprint arXiv:2606.08091}} (\bibinfo{year}{2026}).
\newblock


\bibitem[Wu et~al\mbox{.}(2026)]%
        {modularrsi}
\bibfield{author}{\bibinfo{person}{Siwei Wu}, \bibinfo{person}{Jincheng Ren}, \bibinfo{person}{Yizhi Li}, \bibinfo{person}{Haau-Sing Li}, \bibinfo{person}{Chengran Yang}, \bibinfo{person}{Xudong Ma}, \bibinfo{person}{Yuxuan Zhang}, \bibinfo{person}{Weicheng Gu}, \bibinfo{person}{Jian Yang}, \bibinfo{person}{Riza Batista-Navarro}, {et~al\mbox{.}}} \bibinfo{year}{2026}\natexlab{}.
\newblock \showarticletitle{ModularRSI: Modular and generalizable recursive harness self-improvement}.
\newblock \bibinfo{journal}{\emph{arXiv preprint arXiv:2609.14857}} (\bibinfo{year}{2026}).
\newblock


\bibitem[Yang et~al\mbox{.}(2026)]%
        {effectmaker}
\bibfield{author}{\bibinfo{person}{Shiyuan Yang}, \bibinfo{person}{Ruihuang Li}, \bibinfo{person}{Jiale Tao}, \bibinfo{person}{Shuai Shao}, \bibinfo{person}{Qinglin Lu}, {and} \bibinfo{person}{Jing Liao}.} \bibinfo{year}{2026}\natexlab{}.
\newblock \showarticletitle{EffectMaker: Unifying reasoning and generation for customized visual effect creation}. In \bibinfo{booktitle}{\emph{Proceedings of the IEEE/CVF Conference on Computer Vision and Pattern Recognition}}. \bibinfo{pages}{16108--16117}.
\newblock


\bibitem[Zhang et~al\mbox{.}(2023)]%
        {zhang2023controlnet}
\bibfield{author}{\bibinfo{person}{Lvmin Zhang}, \bibinfo{person}{Anyi Rao}, {and} \bibinfo{person}{Maneesh Agrawala}.} \bibinfo{year}{2023}\natexlab{}.
\newblock \showarticletitle{Adding conditional control to text-to-image diffusion models}. In \bibinfo{booktitle}{\emph{2023 IEEE/CVF International Conference on Computer Vision (ICCV)}}. IEEE, \bibinfo{pages}{3813--3824}.
\newblock


\bibitem[Zhang et~al\mbox{.}(2026)]%
        {zhang2026intentedit}
\bibfield{author}{\bibinfo{person}{Yuxuan Zhang}, \bibinfo{person}{Shijia Huang}, {and} \bibinfo{person}{Liwei Wang}.} \bibinfo{year}{2026}\natexlab{}.
\newblock \showarticletitle{IntentEdit: Multi-Agent Reasoning for Intent-Driven Complex Image Editing}. In \bibinfo{booktitle}{\emph{Proceedings of the IEEE/CVF Conference on Computer Vision and Pattern Recognition}}. \bibinfo{pages}{8776--8785}.
\newblock


\bibitem[Zhang et~al\mbox{.}(2024)]%
        {zhang2024ssr}
\bibfield{author}{\bibinfo{person}{Yuxuan Zhang}, \bibinfo{person}{Yiren Song}, \bibinfo{person}{Jiaming Liu}, \bibinfo{person}{Rui Wang}, \bibinfo{person}{Jinpeng Yu}, \bibinfo{person}{Hao Tang}, \bibinfo{person}{Huaxia Li}, \bibinfo{person}{Xu Tang}, \bibinfo{person}{Yao Hu}, \bibinfo{person}{Han Pan}, {et~al\mbox{.}}} \bibinfo{year}{2024}\natexlab{}.
\newblock \showarticletitle{Ssr-encoder: Encoding selective subject representation for subject-driven generation}. In \bibinfo{booktitle}{\emph{2024 IEEE/CVF Conference on Computer Vision and Pattern Recognition (CVPR)}}. IEEE, \bibinfo{pages}{8069--8078}.
\newblock


\bibitem[Zhang et~al\mbox{.}(2025)]%
        {zhang2025easycontrol}
\bibfield{author}{\bibinfo{person}{Yuxuan Zhang}, \bibinfo{person}{Yirui Yuan}, \bibinfo{person}{Yiren Song}, \bibinfo{person}{Haofan Wang}, {and} \bibinfo{person}{Jiaming Liu}.} \bibinfo{year}{2025}\natexlab{}.
\newblock \showarticletitle{Easycontrol: Adding efficient and flexible control for diffusion transformer}. In \bibinfo{booktitle}{\emph{2025 IEEE/CVF International Conference on Computer Vision (ICCV)}}. IEEE, \bibinfo{pages}{19513--19524}.
\newblock


\bibitem[Zheng et~al\mbox{.}(2026)]%
        {vibevideoagent}
\bibfield{author}{\bibinfo{person}{Xuanyu Zheng}, \bibinfo{person}{Luoyuan Zhang}, \bibinfo{person}{Yancheng Long}, \bibinfo{person}{Haoyang Xu}, \bibinfo{person}{Muxi Diao}, \bibinfo{person}{Yuzhe Chen}, \bibinfo{person}{Kaiyu Jiang}, \bibinfo{person}{Bin Wen}, {and} \bibinfo{person}{Tingting Gao}.} \bibinfo{year}{2026}\natexlab{}.
\newblock \showarticletitle{VibeVideoAgent: Closing the Perceptual Loop for Code-Driven Video Generation}.
\newblock \bibinfo{journal}{\emph{arXiv preprint arXiv:2611.34237}} (\bibinfo{year}{2026}).
\newblock


\bibitem[Zheng(2026)]%
        {proxyeditor}
\bibfield{author}{\bibinfo{person}{Yuanhong Zheng}.} \bibinfo{year}{2026}\natexlab{}.
\newblock \showarticletitle{ProxyEditor: Learning Task-Agnostic Video Editing via Edit-Local Executable 3D Proxies}.
\newblock \bibinfo{journal}{\emph{arXiv preprint arXiv:2612.10888}} (\bibinfo{year}{2026}).
\newblock


\bibitem[Zhou et~al\mbox{.}(2026)]%
        {proxyup}
\bibfield{author}{\bibinfo{person}{Zanwei Zhou}, \bibinfo{person}{Jiazhong Cen}, \bibinfo{person}{Jiemin Fang}, \bibinfo{person}{Yumeng He}, \bibinfo{person}{Chen Yang}, \bibinfo{person}{Sikuang Li}, \bibinfo{person}{Fanpeng Meng}, \bibinfo{person}{Zhikuan Bao}, \bibinfo{person}{Wei Shen}, {and} \bibinfo{person}{Qi Tian}.} \bibinfo{year}{2026}\natexlab{}.
\newblock \showarticletitle{ProxyUp: Training-Free Proxy-Conditioned Video Generation for Controllable Dynamics}.
\newblock \bibinfo{journal}{\emph{arXiv preprint arXiv:2607.03732}} (\bibinfo{year}{2026}).
\newblock


\end{thebibliography}
\ifshowsupplement
  \clearpage
\onecolumn
\section*{Supplementary Material}
\appendix
\definecolor{PromptInk}{HTML}{174F51}
\definecolor{PromptEdge}{HTML}{BED5D4}
\definecolor{PromptPaper}{HTML}{F5F9F9}
\newcommand{\promptcard}[5]{%
  \par\noindent\begingroup
  \setlength{\fboxsep}{6pt}\setlength{\fboxrule}{0.5pt}%
  \fcolorbox{PromptEdge}{PromptPaper}{%
    \begin{minipage}[c]{84pt}
    \centering\includegraphics[width=82pt,height=#1,keepaspectratio]{figures/prompts/#2.jpg}
    \end{minipage}\hspace{10pt}%
    \begin{minipage}[c]{\dimexpr\linewidth-94pt-2\fboxsep-2\fboxrule\relax}
    \raggedright
    {\sffamily\bfseries\color{PromptInk}#3\hfill #4\par}
    \smallskip
    #5
    \end{minipage}%
  }\par\endgroup\medskip}
\newcommand{\editround}[3]{%
  \par{\sffamily\bfseries\color{PromptInk}Round #1\enspace\textperiodcentered\enspace #2}\par
  #3\par}
\section{Full Input Prompts}
\subsection{Teaser}
The six inputs follow Fig.~\ref{fig:teaser} from top to bottom and from left to right within each row. Each frame shows the image supplied with the corresponding prompt.\par\medskip
\promptcard{65pt}{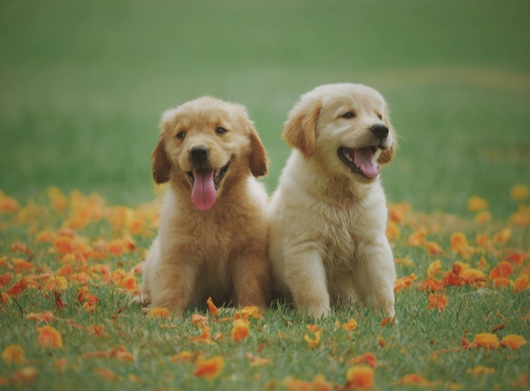}{Fig. 1(a)\enspace left\quad Delayed puppy lift}{Temporal}{%
Two golden retriever puppies sit side by side on green grass scattered with orange petals. Both puppies stay fully seated on the ground, with no lift at all, until 1.5 seconds. After 1.5 seconds both puppies rise together at the same speed and are still rising at 3.0 seconds. The grass, petals, and background stay still.}

\promptcard{65pt}{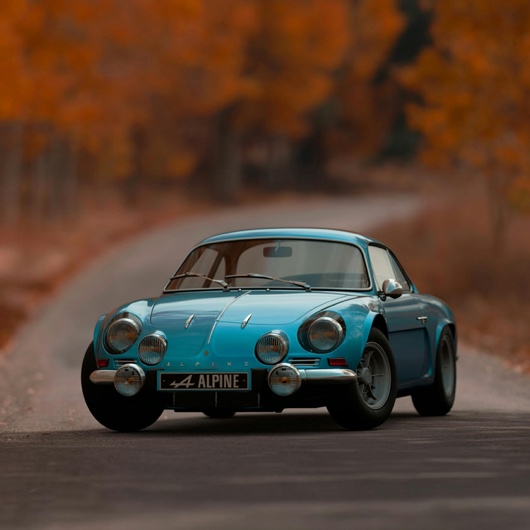}{Fig. 1(a)\enspace right\quad Car explosion}{Temporal}{%
A turquoise vintage Alpine sports car sits still on an autumn road. The car, road, and orange trees stay completely intact, with no fire, no smoke, and no debris, until 1.5 seconds. At 1.5 seconds the whole car detonates into one huge bright orange fireball. By 2.5 seconds the fireball is larger than the car and fills the center of the frame. Nothing burns before 1.5 seconds. The camera stays fixed.}

\promptcard{65pt}{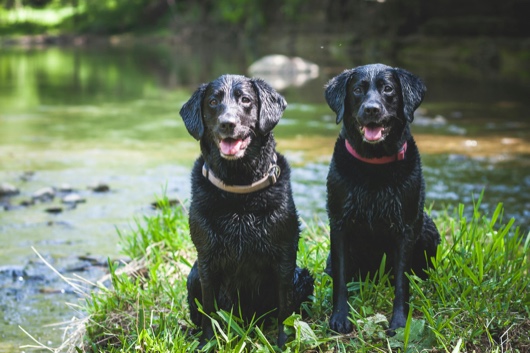}{Fig. 1(b)\enspace left\quad Selective dissolution}{Spatial}{%
Two wet black dogs sit side by side on grass beside a river. Only the dog on the left, the one with the tan collar, dissolves into pale mist from 0.5 seconds to 2.5 seconds. The dog on the right, the one with the pink collar, stays completely solid and unchanged. The river and grass stay still.}

\promptcard{65pt}{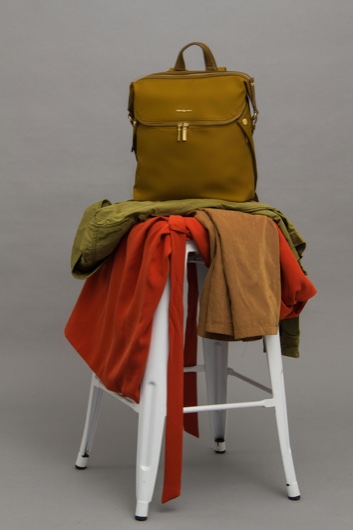}{Fig. 1(b)\enspace right\quad Backpack compression}{Spatial}{%
A mustard-yellow backpack sits on clothes draped over a white metal stool. Only the backpack is crushed downward into a flat pad. The orange, green, and brown clothes keep their folds, and the white stool does not bend. The gray background stays empty.}

\promptcard{65pt}{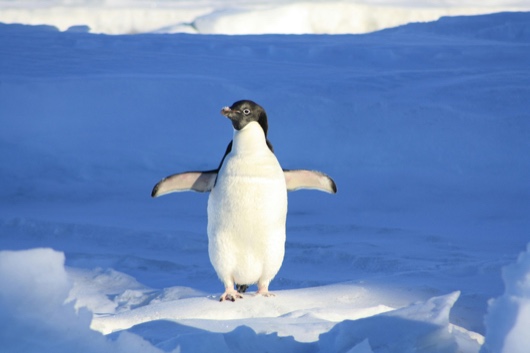}{Fig. 1(c)\enspace left\quad Gold penguin}{Appearance}{%
An Adelie penguin stands with both flippers out on bright snow. The whole penguin, white belly and black head included, turns into polished mirror-gold metal and keeps the same pose. By 2.0 seconds the penguin is solid gold from beak to feet. The snow stays white and blue. The penguin does not grow, melt, or change pose.}

\promptcard{65pt}{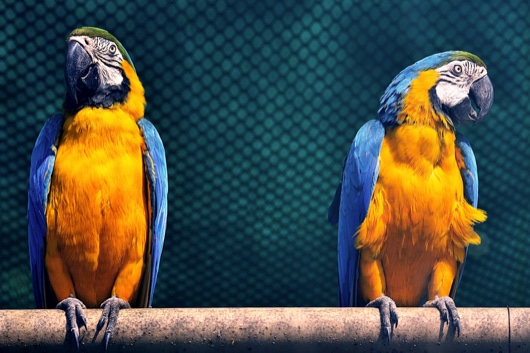}{Fig. 1(c)\enspace right\quad Flaming macaws}{Appearance}{%
Two blue-and-yellow macaws sit on a metal perch against a teal fence. Their feathers become bright orange fire while both birds keep their pose and size. By 2.0 seconds both birds are covered in flames. The metal perch and the teal fence do not burn. There is no gold, no chrome, and the birds do not melt into liquid.}

\clearpage
\subsection{Comparisons and Ablations}
\label{sec:suppl_qual_prompts}
The first four prompts correspond to Fig.~\ref{fig:benchmark_qualitative}. Figures~\ref{fig:control_ablation_examples} and~\ref{fig:harness_evolution_ablation} use the requests below for the conditioning, coding model, and harness comparisons.\par\medskip
\promptcard{47pt}{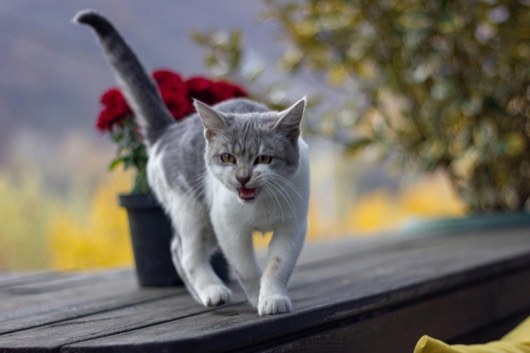}{Fig. 3(a)\quad Eye pop}{Temporal}{%
A gray-and-white cat stalks forward across a wooden outdoor surface in a fixed medium shot. At 0.5 seconds its brown-irised eyes pop forward into huge cartoonish eyeballs. While the eyes remain extended, give them exactly two brief outward bobs beginning at 1.0 and 2.125 seconds, with a steady hold between the two bobs.}

\promptcard{47pt}{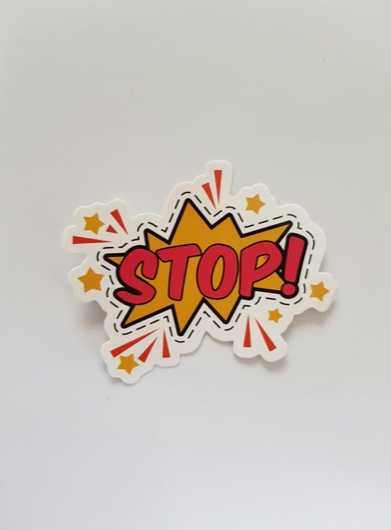}{Fig. 3(b)\quad Emerald lettering}{Mixed}{%
A flat comic sticker reading STOP rests on a plain white surface. At 0.5 seconds the sticker letters change into glossy emerald enamel, and by 2.0 seconds every letter is emerald. The paper shape stays flat. Nothing cuts the sticker.}

\promptcard{47pt}{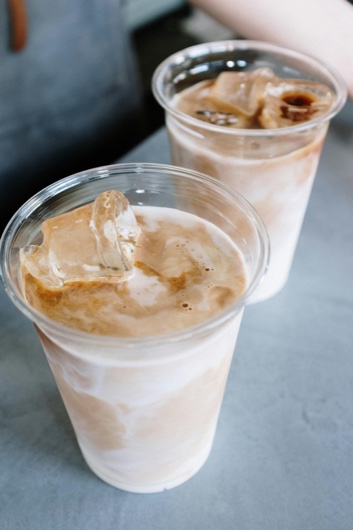}{Fig. 3(c)\quad Ice on the rear cup}{Spatial}{%
Two iced coffees sit on a gray table, one large cup in front and one smaller cup behind it. A clear blue ice crust grows over only the rear cup. The front cup stays an ordinary iced coffee, with no ice crust.}

\promptcard{47pt}{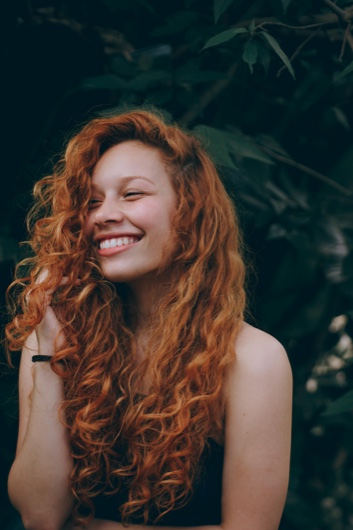}{Fig. 3(d)\quad Snow-white curls}{Appearance}{%
A smiling woman with long curly red hair poses against green foliage. Her hair turns snow white while keeping its curls. Her clothes and the green leaves stay their original colors.}

\promptcard{47pt}{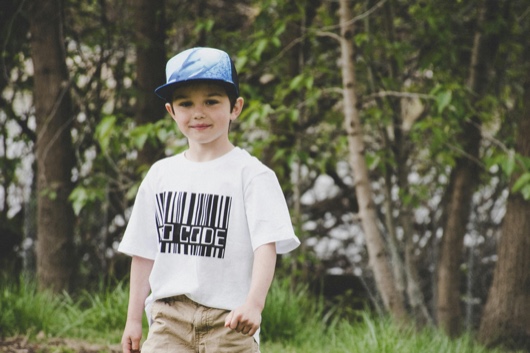}{Fig. 4(a)\quad Partial disintegration}{V2V conditioning and coding models}{%
A young boy in a white graphic t-shirt and blue cap stands in a park setting. Confined strictly to the arm and half of the torso on screen-left, his figure begins to crumble and shatter downward into solid stone-like fragments and debris while the rest of his body remains intact. The broken chunks collapse into a pile on the grassy ground amid subtle dust. The camera remains stationary throughout the disintegration.}

\promptcard{47pt}{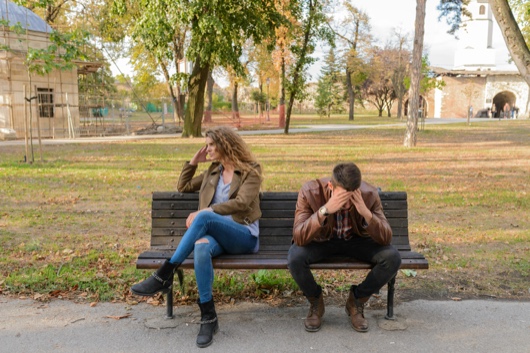}{Fig. 4(b)\quad Selective compression}{V2V conditioning and coding models}{%
A man and woman sit separated and upset on a wooden park bench outdoors. A single giant hand reaches in from screen-right and grabs only the woman sitting on the right side of the bench, squeezing her like soft clay. As the fingers compress tightly, only the woman deforms and flattens into a marbled lump of putty, leaving the man and the rest of the bench intact.}

\promptcard{47pt}{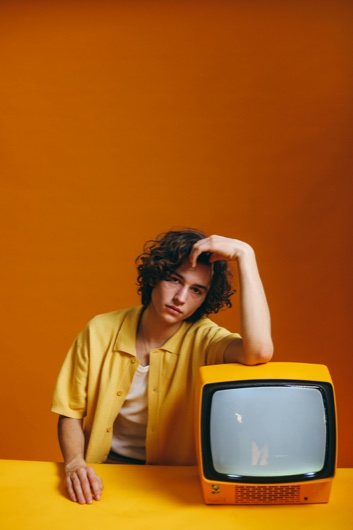}{Fig. 5(a)\quad Tuxedo transformation}{Inference Harness Adaptation}{%
A young man in a yellow shirt leans on a vintage yellow television against an orange wall. His yellow shirt becomes a black red-carpet tuxedo jacket. The television and the orange wall stay yellow and orange.}

\promptcard{47pt}{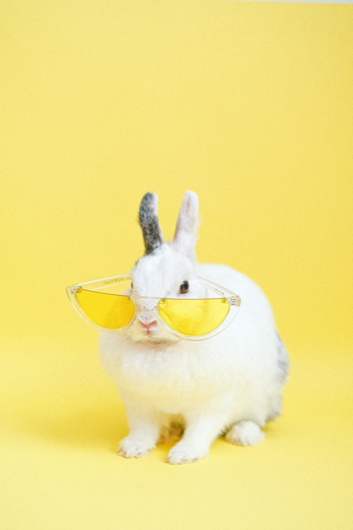}{Fig. 5(b)\quad Heart-shaped lenses}{Inference Harness Adaptation}{%
A white rabbit wearing yellow sunglasses sits on a flat yellow background. From 0.5 seconds to 2.0 seconds the sunglass lenses become heart-shaped pink glass. The fur stays white and the background stays yellow. No black symbiote appears.}

\clearpage
\subsection{Interactive Refinement}
Each sequence in Fig.~\ref{fig:interactive_refinement} uses the same first frame across rounds. The short headings summarize each request. The text beneath each heading gives the full generation prompt for that round.\par\medskip
\promptcard{76pt}{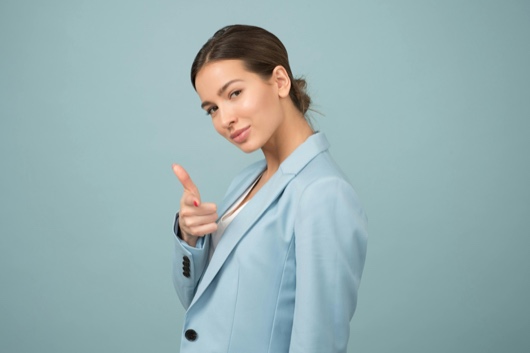}{Fig. 6(a)\quad Light ribbon}{Trajectory}{%
\editround{0}{Trace an irregular hand path}{A woman in a light blue blazer gestures in front of a plain backdrop. Her gesturing hand moves on a random, irregular path. A cyan light ribbon follows only that hand. Her blazer, face, and the backdrop stay unchanged.}
\smallskip
\editround{1}{Draw circles with the same hand}{A woman in a light blue blazer gestures in front of a plain backdrop. Her gesturing hand draws circles in the air. A cyan light ribbon follows only that hand. Her blazer, face, and the backdrop stay unchanged.}}

\promptcard{76pt}{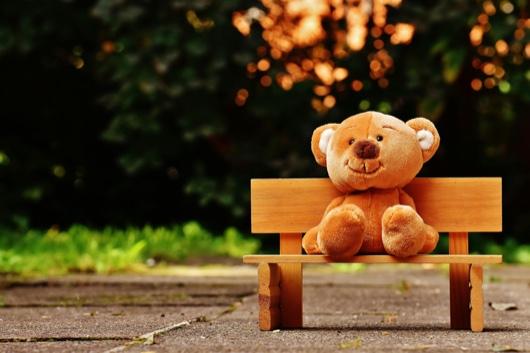}{Fig. 6(b)\quad Puppy}{Breed and scale}{%
\editround{0}{Turn the teddy into a tan puppy}{A small brown teddy bear sits on a miniature wooden bench on a paved path. Only the teddy bear turns into a small fluffy tan puppy sitting in the same place. The wooden bench stays wood, and the path stays empty around it.}
\smallskip
\editround{1}{Make it a spotted Dalmatian}{A small brown teddy bear sits on a miniature wooden bench on a paved path. Only the teddy bear turns into a white Dalmatian with black spots sitting in the same place. The wooden bench stays wood, and the path stays empty around it.}
\smallskip
\editround{2}{Make the Dalmatian larger}{A small brown teddy bear sits on a miniature wooden bench on a paved path. Only the teddy bear turns into a large white Dalmatian with black spots sitting in the same place, clearly bigger than the teddy bear. The wooden bench stays wood, and the path stays empty around it.}}

\promptcard{76pt}{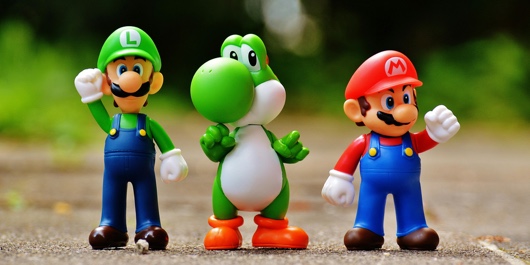}{Fig. 6(c)\quad Middle melt}{Duration and material}{%
\editround{0}{Melt only the middle toy, quickly}{Three figurines stand in a row on stone, with a blurred green background. Starting at 1.0 seconds the middle figurine melts quickly and is finished by about 1.6 seconds. The other two stay solid and still.}
\smallskip
\editround{1}{Slow down the same melt}{Three figurines stand in a row on stone, with a blurred green background. Starting at 1.0 seconds the middle figurine melts slowly and finishes near 2.75 seconds. The other two stay solid and still.}
\smallskip
\editround{2}{Make the melt gold with sparkles}{Three figurines stand in a row on stone, with a blurred green background. Starting at 1.0 seconds the middle figurine melts slowly into bright gold, with golden sparkles over the melt, and finishes near 2.75 seconds. The other two stay solid and still.}}

\clearpage
\section{Agent Skills}
\label{sec:suppl_skills}
The coding agent uses two complementary skills. VFX-to-Proxy Reconstruction recovers an executable scene from a finished shot. Agentic Proxy Programming constructs a new scene from a first frame and an instruction. We present the reconstruction skill, the handwritten starting point for inference, and the final skill used for the main benchmark. Appendix~\ref{sec:supp_evolution} describes how the agent adapts its authoring harness.

\newcommand{\skillbox}[2]{%
  \par\medskip\noindent\begingroup
  \setlength{\fboxsep}{9pt}\setlength{\fboxrule}{0.5pt}%
  \fcolorbox{PromptEdge}{PromptPaper}{%
  \begin{minipage}{\dimexpr\linewidth-2\fboxsep-2\fboxrule\relax}
  \raggedright{\sffamily\bfseries\color{PromptInk}#1\par}\smallskip
  #2\end{minipage}}\par\endgroup\medskip}
\newcommand{\skillstep}[1]{\par\smallskip\textbf{#1}\enspace}
\newcommand{\skillcode}[1]{\texttt{\detokenize{#1}}}

\subsection{VFX-to-Proxy Reconstruction Skill}
The agent receives the effect category, description, source video, and nine timestamped frames. It reconstructs the visible progression of the effect by coordinating scene geometry, motion, and appearance on the source timeline.

\skillbox{Reconstruct a finished effect on its source timeline}{%
Watch \skillcode{reference.mp4} and inspect \skillcode{source_contact.jpg} in time order. Reproduce the subject's position and action, the framing of the shot, and the region where the effect occurs. Color the subject, environment, and effect. Use the supplied frame count, frame rate, and resolution.
\skillstep{Scene and motion}
Export \skillcode{build(ctx)} from \skillcode{proxy.mjs}. Place colored geometry with \skillcode{point(u, v, z)}. The image coordinates are normalized, $v$ increases downward, and larger $z$ is closer to the camera. Use \skillcode{track(keys, frame)} for keyframe interpolation. Return \skillcode{update(t, frame)} and a description of the representation. Do not use external resources, textures, source frames as images, or \skillcode{Math.random()}.
\skillstep{Review}
Run \skillcode{python3 render_proxy.py}. In the review workflow, inspect \skillcode{proxy_review.jpg} alongside the source. Check framing, subject visibility, action, and effect timing. Correct missing subjects or empty frames. Allow at most two further renders.}

\noindent\textbf{Temporal reconstruction.}
The agent brackets each transition between timestamped observations and inspects the intervening footage to refine its timing. At source frame rate $r$, the program evaluates frame $f$ at $t=f/r$, combining discrete visibility changes with interpolated motion. We resample the rendered proxy and source video on a shared timeline.

\noindent\textbf{Spatial layout.}
The agent places geometry relative to the subject and background landmarks, preserving depth order for occlusion. It reproduces camera motion through its visible effect on framing. In a crane shot, for example, the program gradually enlarges the portrait and shifts it upward.

\noindent\textbf{Appearance changes.}
Independent color and opacity tracks let the agent change a moving subject's appearance. In a portrait transformation, the program fades out short gray hair as longer hair appears, briefly overlaying a translucent veil. A shared zoom moves all layers together while each follows its own opacity curve.

\noindent\textbf{Effect dynamics.}
A shared animation parameter synchronizes coupled changes. During compression, the lower edge of the press controls both the head's vertical scale and its position, keeping the chin nearly stationary through each rebound. Separate tracks capture events with different lifetimes, such as a burst of snow spray that subsides while individual flakes continue to drift.

\subsection{Minimal Handwritten Inference Skill}
\skillbox{Primitive Proxy Generation (P0)}{%
Given the first frame and instruction, write \skillcode{proxy.mjs} in Three.js to show what changes, where, and when.
\skillstep{People}
Use an ellipsoid for the head, an ellipsoid or cylinder for the torso, and one or two cylinders per limb. Pose with group rotations. Indicate clothing by color. Omit facial details, hair, fingers, garments, and rigs.
\skillstep{Scene}
Match framing, subject placement, relative sizes, and dominant colors. Use a solid background, a ground plane if visible, and simple solids for essential props and landmarks.
\skillstep{Appearance}
Use flat colors with \skillcode{MeshBasicMaterial}. Express material changes through color, opacity, or silhouette. Omit textures, gradients, custom shaders, lighting, shadows, reflections, and post-processing.
\skillstep{Effects}
Use sparse colored spheres for particles. For fire, raise red, orange, and yellow spheres from the source and fade them out. Represent a continuous effect region with one coarse shape.
\skillstep{Motion}
Place keyframes at the onset, intermediate events, and endpoint. Linearly interpolate object and camera transforms, color, and opacity. Deform by scaling. Avoid physics and custom mesh deformation.
\skillstep{Review}
Use only the supplied Three.js context, without helper libraries. Run \skillcode{python3 render_proxy.py} and inspect \skillcode{proxy_review.jpg}. Correct errors within the render budget. Preserve timing, target regions, and unaffected subjects. Keep the geometry simple throughout.}

\clearpage
\subsection{Final Inference Skill}
For the main benchmark, Claude Sonnet 5-5 reuses the skill selected by Inference Harness Adaptation for every first frame and instruction. We group the guidelines by authoring decision, including the timing and subject controls from the task brief shared by both Claude ablation settings.

\skillbox{Ground the scene in the first frame}{%
\skillstep{Composition}
Inspect the input image before designing the shot. Record the subject, pose, framing, dominant colors, lighting, and background objects in program comments. Match the subject's position, size, and orientation at frame zero. Choose the camera distance to preserve the crop. Keep the camera locked unless the brief calls for motion. For an orbit or push-in, keyframe azimuth, distance, and height.
\skillstep{Subjects}
Build each animal or object as a connected group of parts that can move together or relative to one another. Do not add a person to a shot without one. For people, use \skillcode{buildPerson}. Match skin tone, hair, clothing, facial features, and orientation to the first frame. Use the full-body rig if the frame extends below the waist.}

\skillbox{Program when, where, and how the effect unfolds}{%
\skillstep{Timing}
Identify the onset, peak, duration, and requested final state. Read the frame rate $r$ and total frame count $F$ from the configuration. Convert a time $t$ in seconds to frame $\mathrm{round}(tr)$, or a fraction $q$ of the shot to $\mathrm{round}(q(F-1))$. Keep the effect invisible before onset while preserving any independently specified subject motion. If the request calls for continued motion, carry it through the last frame.
\skillstep{Placement}
Identify the affected object, body part, or region before placing effect geometry. Establish the subject and environment first. Position the effect relative to its target. For a change of clothing color, animate the garment material directly. For an electric arc, specify its parent and both endpoints.
\skillstep{Appearance and motion}
Select the requested color and effect type. Use \skillcode{emissiveMat} for luminous geometry, \skillcode{bolt.setLevel} for arc intensity, and \skillcode{burst.update} for particle growth and fading. Construct rings, fields, beams, or shape changes using the geometry helpers. Animate position, rotation, or scale with \skillcode{track()} so the proxy shows how the effect grows, travels, or spreads.
\skillstep{Combine controls}
In \skillcode{update(t, frame)}, evaluate subject motion, camera motion, and the effect on the same timeline. Make every requested change recognizable at the specified location and time. Omit unrequested events.}

\skillbox{Match the training proxies and inspect the result}{%
\skillstep{Color and shading}
Use \skillcode{lightRig} with hemispherical lighting, a warm key, and a cool fill. Use \skillcode{MeshStandardMaterial} for smooth shading. Sample colors from the input. Give skin a base tone, highlights, and shadows. Preserve facial detail and hair volume. Model the surroundings with indoor furnishings, outdoor geometry, or a procedural sky and distant silhouettes.
\skillstep{Execution}
Export \skillcode{build(ctx)} and return the frame update function and metadata. Summarize the subject, location, effect, timing, and camera motion in one sentence. Use deterministic procedural variation. Do not fetch resources, load textures, or call \skillcode{Math.random()}.
\skillstep{Visual checks}
Inspect the rendered preview. Compare the opening composition and colors with the first frame. Check the effect just before onset, during its progression, and at the end. Correct missing or misframed subjects, misplaced or mistimed effects, or color mismatches. Revise at most twice and stop when the checks pass.}

\clearpage
\section{Inference Harness Adaptation}
\label{sec:supp_evolution}
\subsection{One-Time Adaptation Before Inference}
\label{sec:evolution_skill}
\skillbox{Inference Harness Adaptation}{%
\textbf{Goal}\quad Adapt the harness once per coding model before inference. Fix the coding model, diffusion renderer, interface, and rendering budget. Reuse the selected harness across new requests.
\skillstep{Input}
A handwritten harness $h_0$, disjoint feedback and selection sets $\mathcal F$ and $\mathcal S$, and a proposal budget $T$.
\skillstep{Output}
The highest-scoring harness $h^\star$ in the candidate pool.

\skillstep{Stage 1. Generate candidates}
Choose a parent from the pool. For each feedback request, inspect the first frame, brief, program, execution log, proxy, and diffusion output. Use the training reconstruction as a reference when available. Record failures and identify where the result first departs from the brief. If a cue disappears during synthesis, examine its extent, contrast, and duration. Keep selection requests, programs, and judgments hidden from the reviser.

\skillstep{Revise and validate}
Generalize recurring operations into instructions or helpers with scene-specific parameters. Document the observations supporting each change. Exclude case identifiers and fixed answers. Verify the interface and render the example before adding a proposal to the pool. Reuse a parent's feedback to explore alternative revisions.

\skillstep{Stage 2. Rank the frozen pool}
Generate one proxy and one final video per harness and selection request under matched settings. Compare every unordered pair in both orders, hiding version labels. Evaluate proxies and final shots separately. Record the evidence for each vote. Select the highest combined score after all comparisons.

\par\medskip\hrule\medskip
{\sffamily\bfseries\color{PromptInk}Algorithm 1. Inference Harness Adaptation\par}\smallskip
\begin{tabular}{@{}r@{\quad}l@{}}
1 & $\mathcal H\gets\{h_0\}$\\
2 & \textbf{for} $t=1,\ldots,T$ \textbf{do}\\
3 & \quad $h\gets\textsc{ChooseParent}(\mathcal H,t)$\\
4 & \quad $B\gets\textsc{CollectFeedback}(h,\mathcal F)$\\
5 & \quad $h'\gets\textsc{Revise}(h,B)$\\
6 & \quad \textbf{if} $\textsc{Validate}(h')$ \textbf{then} $\mathcal H\gets\mathcal H\cup\{h'\}$\\
7 & \textbf{for each} $h_i\in\mathcal H$ \textbf{do} $U_i\gets\textsc{Generate}(h_i,\mathcal S)$\\
8 & \textbf{for each} $i<j$ \textbf{do}\\
9 & \quad $\textsc{CompareBothOrders}(U_i.\mathrm{proxy},U_j.\mathrm{proxy},\mathcal S)$\\
10 & \quad $\textsc{CompareBothOrders}(U_i.\mathrm{video},U_j.\mathrm{video},\mathcal S)$\\
11 & \textbf{return} a maximizer of $J(h)$ over $\mathcal H$ using all recorded votes
\end{tabular}}

\paragraph{Aggregating preferences.}
Let $r_d^{(o)}(i,j;x)$ be the vote for $h_i$ against $h_j$ on criterion $d$ for request $x$ in order $o$, with values $1$, $1/2$, and $0$ for a win, tie, and loss. Each comparison supplies complementary votes for the two candidates. In the row order of Table~\ref{tab:harness_pairwise}, we compute
\begin{equation}
q_d(h_i)=\frac{\sum_{x\in\mathcal S}\sum_{j\ne i}\sum_{o=1}^{2}r_d^{(o)}(i,j;x)}
{2|\mathcal S|(|\mathcal H|-1)}.
\end{equation}
Suppressing the argument $h_i$, the two scores in Eq.~\eqref{eq:skill_selection} are
\begin{equation}
Q_p=\frac{10q_1+15q_2+15q_3}{40},\qquad
Q_v=\frac{30q_4+10q_5+10q_6+10q_7}{60}.
\end{equation}

\clearpage
\subsection{Development Set Construction}
We select 20 VFXProxy40K clips with distinct first frames and retain their original captions. The fixed split pairs related control operations across different effects. For example, compression and inflation provide feedback for revising deformation rules, while deflation tests how well the resulting rules transfer.
\begin{center}
\begin{tabular*}{\linewidth}{@{\extracolsep{\fill}}lll@{}}
\toprule
Control operation & Feedback cases & Selection cases\\
\midrule
Camera and subject motion & Orbit, levitation & Crane up\\
Deformation & Compression, inflation & Deflation\\
Material change & Crystallization, mirror water & Rainbow slime\\
Particles & Snow, swirling petals & Embers and ash\\
Appearance and disappearance & Portal opening, flash occlusion & Hat and beard growth\\
Multi-stage change & Mechanical face, samurai attire & Robe to kimono\\
Combined operations & --- & Burning suit, puppy interaction\\
\bottomrule
\end{tabular*}
\end{center}
\paragraph{Feedback set (12 requests).}
For each parent harness, the agent programs effects from first frames and captions. The reviser compares the code and execution log with six evenly spaced frames each from the training reconstruction, the authored proxy, and the diffusion output. Only the reviser sees the reconstruction. It uses recurring discrepancies across requests to revise the shared harness. P0 produced 11 feedback pairs, omitting compression, and P1 produced all 12.

\paragraph{Selection set (8 requests).}
Each candidate produces one proxy and one final shot per selection request. We reuse these outputs for every pairwise comparison in Section~\ref{sec:pairwise_harness}. Only the eight selection requests contribute to the reported scores. The reviser has no access to their inputs, outputs, or scores.

\subsection{Adaptation of the Authoring Harness}
\label{sec:harness_changes}
\label{sec:pairwise_harness}
We illustrate Inference Harness Adaptation with GPT-6.2 Sol in Codex. Starting from P0 (Appendix~B.2), the agent inspects how the frozen renderer interprets its proxies and revises reusable instructions and tools in a separate context. P1 extends P0, and P2 and P3 explore alternative revisions of P1. Preliminary five-point ratings of adherence, effect strength, and layout guided parent selection. P1 and P2 tied, so P1 remained the parent of P3. We then ranked all four candidates by pairwise preference on the same eight selection requests.
\begin{center}
\captionof{table}{\textbf{Harness selection by pairwise preference.} P2 achieves the highest combined score on eight selection requests, improving from 24.5 for the handwritten P0 to 62.7. Proxy and final-video scores contribute 40\% and 60\%, respectively. Bold marks the highest score in each row.}
\label{tab:harness_pairwise}
\begin{tabular*}{.97\linewidth}{@{\extracolsep{\fill}}llrrrrr@{}}
\toprule
Stage & Criterion & Weight & P0 & P1 & P2 & P3\\
\midrule
Proxy & First-frame fidelity & 10\% & 0.0 & 50.0 & \textbf{78.1} & 71.9\\
& Dynamics & 15\% & 6.3 & 62.5 & \textbf{83.3} & 47.9\\
& Instruction adherence & 15\% & 18.8 & \textbf{67.7} & 62.5 & 51.0\\
\midrule
Final video & Instruction adherence & 30\% & 34.4 & \textbf{62.5} & 59.4 & 43.8\\
& Effect depiction & 10\% & 37.5 & 39.6 & \textbf{64.6} & 58.3\\
& Visual quality & 10\% & 27.1 & \textbf{68.8} & 41.7 & 62.5\\
& Temporal and subject consistency & 10\% & 39.6 & 49.0 & 45.8 & \textbf{65.6}\\
\midrule
\multicolumn{2}{l}{Proxy score} & 40\% & 9.4 & 61.3 & \textbf{74.2} & 55.1\\
\multicolumn{2}{l}{Final-video score} & 60\% & 34.5 & \textbf{57.5} & 55.0 & 53.0\\
\rowcolor{PromptPaper}\multicolumn{2}{l}{Combined score} & 100\% & 24.5 & 59.0 & \textbf{62.7} & 53.8\\
\bottomrule
\end{tabular*}
\end{center}

\paragraph{Evaluation protocol.}
GPT-6.2 Sol serves as both author and judge. For each selection request, it compares all six pairs using the first frame, instruction, constraint checklist, and two anonymous grids of 49 frames each. We average votes across both presentation orders to reduce order sensitivity (Appendix~\ref{sec:evolution_skill}). Reversing the order changed 66 of 336 criterion-level judgments, including 20 of 48 for temporal and subject consistency.

The boxes below excerpt each harness's instructions. Table~\ref{tab:harness_files} summarizes the accompanying tools.

\clearpage
\paragraph{P0. A handwritten primitive baseline (24.5).}
P0 represents the scene with simple solids, flat colors, sparse particles, and linear interpolation. It supplies no rig or example program. The reviser can extend these conventions while retaining the same Three.js interface and budget of three proxy renders per request. P0 scores 9.4 for proxies and 34.5 for final videos.

\skillbox{P0 --- Primitive proxy generation \hfill \normalfont\small SKILL.md excerpts}{%
\skillstep{People}
Use one ellipsoid for the head, one ellipsoid or cylinder for the torso, and one or two cylinders per limb. Use simple group rotations for poses.
\skillstep{Effects}
Represent fire, smoke, sparks, and similar effects with a sparse set of small, flat-colored spheres.
\skillstep{Motion}
Set a few keyframes at the requested onset, intermediate beats, and endpoint. Linearly interpolate position, rotation, scale, color, or opacity between them.
\skillstep{Tools}
Use only the supplied Three.js context. Do not import helper libraries or assemble many small primitives to recover fine detail.}

\paragraph{P1. Reusable staging functions (59.0).}
Two observations motivated reusable camera and material controls. In the orbit example, the authored proxy and final video complete the requested rotation, extending beyond the profile view in the reconstruction. P1 generalizes this motion into a camera function parameterized by target, radius, elevation, and azimuth. In the mirror-water example, the renderer supplied a reflection that the proxy expressed only through ground color. P1 adds a mirror plane to control which landmarks appear in the reflection, alongside timing and joint-placement functions, an example program, and review checks.

\skillbox{P1 --- Reusable scene staging \hfill \normalfont\small SKILL.md excerpts}{%
\skillstep{Timing}
List distinct beats and any simultaneous tracks before coding. Use seconds for specified timings and normalized frame progress for unspecified timings.
\skillstep{Attachments}
Stage body, camera and effects separately. Use joint endpoints for bends and crossings, and parent or track worn and held props at their attachment points.
\skillstep{Camera}
For a camera orbit, keep the subject still when specified, use fixed landmarks at more than one depth, and check front, side, rear and return.
\skillstep{Reflection}
Choose a cue that distinguishes the effect from a color change when needed. A mirror should show reflected landmarks under the subject.}

\begin{center}
\captionof{table}{\textbf{Evolution of reusable authoring tools.} Entries count files per group. P2 and P3 extend P1 with different geometry and particle tools. Both implement their particle interfaces in \skillcode{particles.mjs}.}
\label{tab:harness_files}
\begin{tabular*}{.97\linewidth}{@{\extracolsep{\fill}}lrrrr@{}}
\toprule
File or group & P0 & P1 & P2 & P3\\
\midrule
\skillcode{SKILL.md} & 1 & 1 & 1 & 1\\
\skillcode{TASK.md}, \skillcode{API.md}, \skillcode{checks.json} & 0 & 3 & 3 & 3\\
\skillcode{example_proxy.mjs} & 0 & 1 & 1 & 1\\
\skillcode{staging.mjs}, \skillcode{water.mjs} & 0 & 2 & 2 & 2\\
\skillcode{particles.mjs} & 0 & 0 & 1 & 1\\
\skillcode{layers.mjs}, \skillcode{surfaces.mjs} & 0 & 0 & 2 & 0\\
\skillcode{geometry.mjs}, \skillcode{planar.mjs} & 0 & 0 & 0 & 2\\
\midrule
\textbf{Total files} & 1 & 7 & 10 & 10\\
\bottomrule
\end{tabular*}
\end{center}

\clearpage
\paragraph{P2. Shared geometry and separate motion layers (62.7).}
P2 consolidates repeated surface sampling, vertex connectivity, and normal computation from the orbit, inflation, and costume examples into a shared function with shot-specific parameters. A separate screen layer keeps a flash aligned with the frame during camera motion. In the snow example, a dense veil obscured individual flakes in the proxy. P2 introduces a deterministic particle field and checks for scale, motion, and visibility.

\skillbox{P2 --- Geometry and effect layers (selected) \hfill \normalfont\small SKILL.md excerpts}{%
\skillstep{Detail}
Refine the shape, shading or markings of a close-up when a simple proxy loses the expression, material boundary or identifying feature.
\skillstep{Layers}
Keep spatial effects in world or subject space and reserve screen layers for fixed backdrops or effects that move with the image.
\skillstep{Motion}
Stage approach, visible contact and response separately when contact causes a change. Give support, clearance and occlusion distinct cues.
\skillstep{Particles}
For airborne motion, show a readable direction or orbit with silhouette contrast and depth separation.}

\paragraph{P3. Ordered transitions and visibility checks (53.8).}
In the compression example, the proxy flattened on contact, yet the upper body remained visible in the final shot. P3 adds a check for the completed deformation after contact. Repeated contour operations in the flash and mechanical face examples motivate progressively revealed planar strokes, allowing a seam to appear before a material transition. P3 also constructs surfaces from successive cross sections to preserve silhouettes as the viewpoint changes.

\skillbox{P3 --- Transition order and visibility \hfill \normalfont\small SKILL.md excerpts}{%
\skillstep{Event order}
Show the cause, first visible change and completed result when the request calls for them. Use relative positions, shapes and material contrast to make each beat readable.
\skillstep{Visibility}
Keep necessary evidence in view while tracks overlap. Reframe an expanding form to preserve its outline and relevant attachments.
\skillstep{Geometry}
Use a loft for a silhouette defined by cross-sections, a planar stroke for controlled line growth and a particle batch for repeated geometry with deterministic motion.
\skillstep{Review}
Check the opening, a frame at each critical handoff, the strongest overlap and the endpoint. If a cue is absent, fix its earliest failure in source or framing.}

\paragraph{Tool reuse.}
The eight P2 selection programs reuse different subsets of the available tools. Five import the screen layer, three use sampled surfaces, and two use the particle field. None requires the mirror plane.

\paragraph{Selection for inference.}
We select \textbf{P2} for GPT-6.2 Sol under Eq.~\eqref{eq:skill_selection}. P1 leads in final-video quality and instruction adherence, while P2 achieves the strongest proxy dynamics and final effect depiction. P2 and P3 each contain ten files yet score 62.7 and 53.8 overall. Evaluating both the proxy and its rendered effect distinguishes how well these tools serve the requested shot. Appendix~B.3 presents the separate Claude harness used for the main benchmark.

\clearpage
\section{Fine-Grained Control via Program Parameterization}
\label{sec:ed_parameters}

CodeVFX exposes effect timing and placement as editable program parameters. We isolate their influence on the final video by varying one parameter at a time while holding the diffusion prompt fixed.

\paragraph{Experimental design.}
For each effect, GPT-6.2 Sol in Codex writes one Three.js program. We render four proxies by assigning four values to a single constant, with no further calls to the coding agent. The remaining code, first frame, prompt, and sampling seed stay fixed. The prompt describes the effect without specifying the tested value. Each video contains 49 frames at 16\,fps and $832\times480$ resolution.

\begin{figure}[!ht]
\centering
\includegraphics[width=1\linewidth]{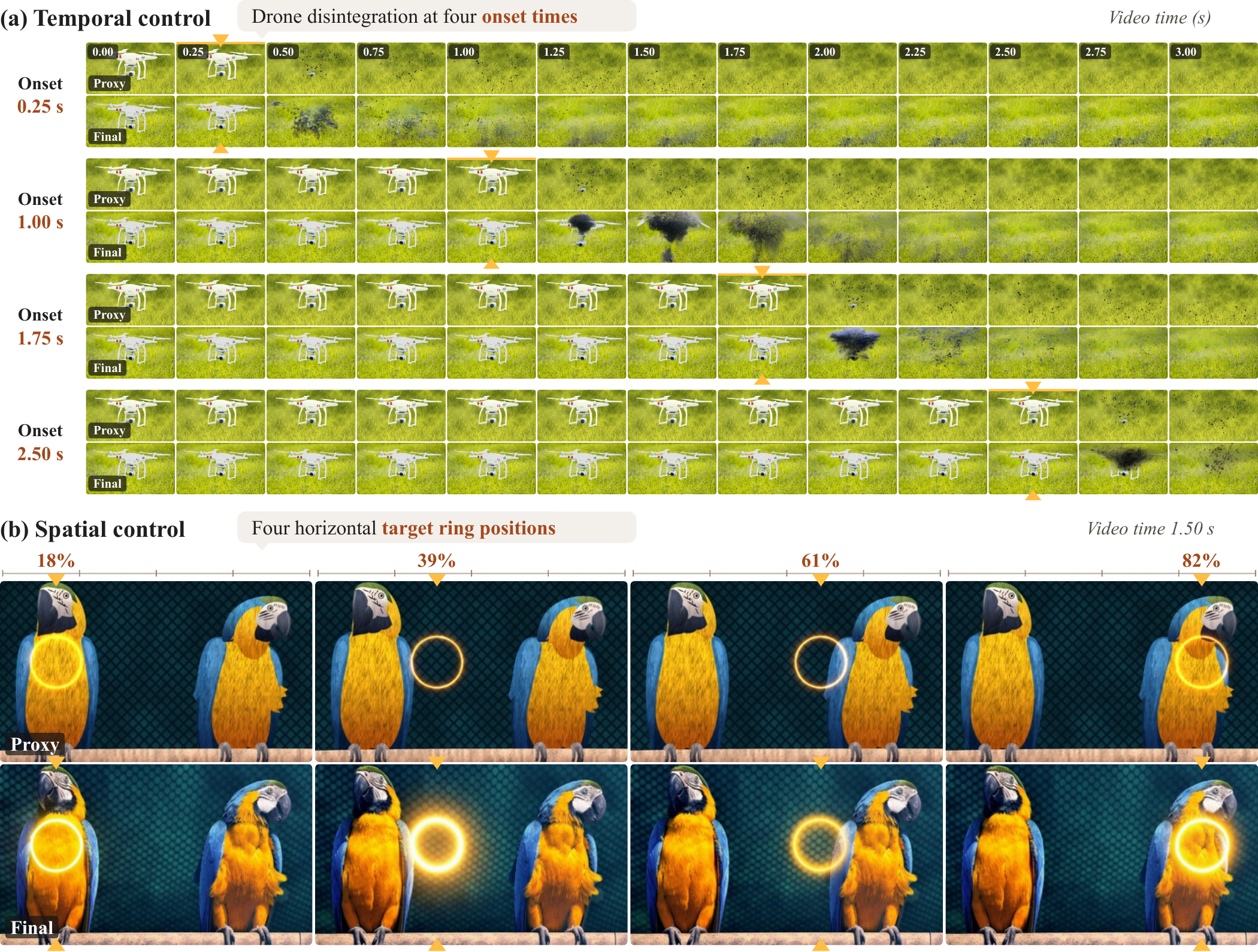}
\caption{\textbf{Direct temporal and spatial control through single-parameter edits.} With the prompt fixed, changing one parameter delays drone disintegration (a) or shifts the ring horizontally (b). In (a), each row pair corresponds to one onset time and columns advance in 0.25\,s steps. In (b), columns compare renders at 1.50\,s. Triangles mark the requested horizontal center as a percentage of frame width measured from the left.}
\Description{Drone disintegration starts progressively later. Four fixed ring positions span the scene from the left parrot to the right parrot.}
\label{fig:ed_scalar}
\end{figure}

\paragraph{Temporal control.}
The four final shots preserve the order of the programmed onset times (0.25, 1.00, 1.75, and 2.50\,s). At 1.50\,s, the first two settings show a cloud of fragments, while the drone remains intact in the other two (Fig.~\ref{fig:ed_scalar}a). By 2.75\,s, disintegration is visible in all four shots.

\paragraph{Spatial control.}
Changing the ring's horizontal center moves the rendered effect between the two parrots (Fig.~\ref{fig:ed_scalar}b). The outer settings place the ring over opposite birds, and the inner settings place it on either side of their midpoint. The program holds the ring's radius and vertical coordinate fixed throughout.

\clearpage
\section{Multi-Round Refinement via Proxy Editing}
\label{sec:ed_round}

We test whether an edit realizes a new request while preserving earlier choices. By comparing incremental editing with regeneration from scratch, we also examine whether the agent can reuse a scene program as constraints accumulate.

\paragraph{Experimental design.}
We construct 20 three-round editing sequences from 19 distinct landscape images in Controllable Open-VFX, with five sequences per control group. GPT-6.2 Sol specifies a core effect and three attributes for each sequence. Each round replaces one distinct attribute and retains the other two and the core effect. All methods follow the same sequence of requests scripted before generation.

\paragraph{Controlled comparisons.}
\emph{Text update} changes the cumulative prompt while retaining the initial proxy. \emph{Proxy update} edits the program while retaining the initial prompt. \emph{Edit + text} combines the same revised proxy with the updated prompt. \emph{Reprogram} uses that updated prompt to build a fresh program. Sharing the initial shot, first frame, renderer, and seed across strategies yields 20 initial videos and 240 revisions.

\paragraph{Evaluation.}
Edit success rate (ESR) measures fulfillment of the new requirement. Constraint retention rate (CRR) measures the fraction of previously satisfied requirements that remain satisfied among those carried forward. We pool both metrics over 60 transitions per strategy. Complete constraint satisfaction (CCS) requires all four current criteria to hold in one shot and is measured separately at each round.

GPT-6.2 Sol and Qwen4-35B-A3B independently evaluate anonymized outputs. GPT-6.2 Sol also scripts the requests and authors the programs in sessions separate from judging. Each judge scores the four criteria individually from a chronological grid of 25 frames sampled every 0.125\,s, without method labels or proxies. We allow a timing tolerance of $\pm0.25$\,s and count ambiguous evidence as failure.

\begin{table}[!ht]
\caption{\textbf{Multi-round control under two automated judges.} Joint editing achieves the highest ESR under both judges. All values are percentages. ESR covers 60 edits per strategy, CRR uses each judge's previously satisfied constraints, and each CCS column covers 20 shots. Bold marks the best result per judge.}
\label{tab:ed_revisions}
\centering
\setlength{\tabcolsep}{10pt}
\begin{tabular}{llrrrrr}
\toprule
Judge & Strategy & ESR $\uparrow$ & CRR $\uparrow$ & CCS at R1 $\uparrow$ & CCS at R2 $\uparrow$ & CCS at R3 $\uparrow$ \\
\midrule
GPT-6.2 Sol & Text update & 31.7 & 96.3 & 25 & 10 & 0 \\
& Proxy update & 41.7 & 94.6 & 30 & 10 & 5 \\
& Reprogram & 65.0 & 96.1 & \textbf{55} & \textbf{60} & 40 \\
\rowcolor{black!8}
& Edit + text & \textbf{71.7} & \textbf{97.4} & \textbf{55} & 55 & \textbf{50} \\
\midrule
Qwen4-35B-A3B & Text update & 28.3 & \textbf{90.1} & 10 & 0 & 0 \\
& Proxy update & 23.3 & 78.7 & 5 & 10 & 0 \\
& Reprogram & 51.7 & 75.2 & 10 & \textbf{15} & \textbf{15} \\
\rowcolor{black!8}
& Edit + text & \textbf{53.3} & 82.9 & \textbf{25} & \textbf{15} & 10 \\
\bottomrule
\end{tabular}
\end{table}

\paragraph{Complementarity of program and prompt editing.}
A fixed proxy can preserve earlier choices while still depicting the behavior targeted for revision. With text updates alone, Qwen4 reports 90.1\% CRR but only 28.3\% ESR (Table~\ref{tab:ed_revisions}). Conversely, an unchanged prompt can conflict with a revised proxy. Updating the prompt to match that proxy raises ESR by 30 percentage points under both judges.

\paragraph{Preservation of accumulated edits.}
To isolate earlier edits, we consider only attributes introduced by a prior revision, still satisfied immediately before the current edit, and still required afterward. Across rounds two and three, joint editing retains 97.8\% (44/45) of these attributes under GPT-6.2 Sol and 88.6\% (31/35) under Qwen4, counting each eligible attribute once per transition.

\paragraph{Cross-Judge Robustness.}
Both judges rank joint editing above either single-input update on ESR. They also report similar overall rates of complete constraint satisfaction for incremental editing and reprogramming, despite differences in absolute scores. Reusing the program reduces median authoring and preview time by 76\% (Appendix~\ref{sec:ed_cost}).
\clearpage
\subsection{Temporal Consistency Across Subsequent Edits}
\newcommand{\edtrajectory}[7]{%
\begin{minipage}{0.83\linewidth}
{\sffamily\bfseries\color{PromptInk}#1}\par
\hfill\begin{minipage}{.86\linewidth}
\begin{tabular*}{\linewidth}{@{}*{4}{>{\centering\arraybackslash}p{.25\linewidth}@{}}}Initial & #2 & #3 & #4\end{tabular*}
\end{minipage}\par
\sbox{\edimage}{\includegraphics[width=.86\linewidth]{figures/edit_#5.jpg}}%
\begin{minipage}[c]{.13\linewidth}\sffamily\small
\edrow{Proxy}{#6}\edrow{Final}{#6}\edrow{Proxy}{#7}\edrow{Final}{#7}%
\end{minipage}\hfill\begin{minipage}[c]{.86\linewidth}\usebox{\edimage}\end{minipage}
\end{minipage}\par\medskip}
\newsavebox{\edimage}
\newcommand{\edrow}[2]{\parbox[c][.25\ht\edimage][c]{\linewidth}{\raggedleft #1\\#2\,s}\par\nointerlineskip}

\begin{figure}[!ht]
\centering
\includegraphics[width=.69\linewidth]{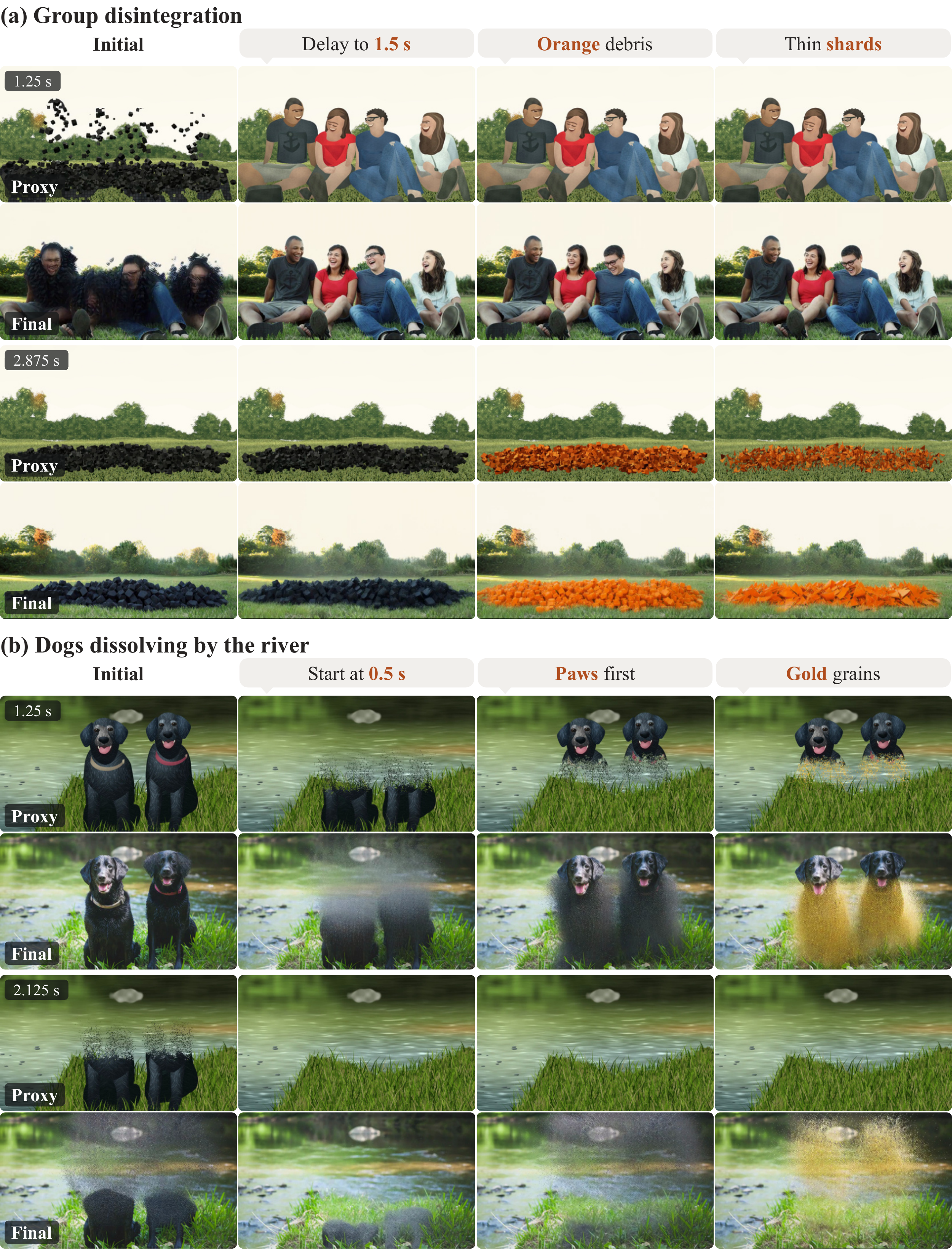}
\caption{\textbf{Preserving an edited onset across later revisions.} The delayed breakup in (a) persists through changes in fragment color and shape. In (b), the earlier dissolution persists as its direction and particle color change. Columns follow the edit sequence, with proxy and final frames paired at each timestamp.}
\Description{Four friends disintegrate later into orange shards. Two dogs dissolve earlier, from the paws upward, into golden grains.}
\label{fig:ed_trajectory}
\end{figure}

\noindent\textbf{Fragment appearance.} Delaying the breakup from 0.5 to 1.5\,s keeps the group intact at 1.25\,s in all three revisions (Fig.~\ref{fig:ed_trajectory}a). Only the initial shot shows fragmentation at that time. The later frames reveal the successive changes from black to orange debris and from cubes to thin shards.

\smallskip
\noindent\textbf{Propagation direction.} Advancing the onset from 1.5 to 0.5\,s makes the dogs' heads dissolve by 1.25\,s (Fig.~\ref{fig:ed_trajectory}b). Reversing the direction preserves the earlier onset but leaves the heads visible as dissolution spreads upward from the paws. The final edit retains both changes while turning the grains gold.

\clearpage
\subsection{Spatial and Appearance Consistency Under Retiming}
\begin{figure}[!ht]
\centering
\includegraphics[width=.69\linewidth]{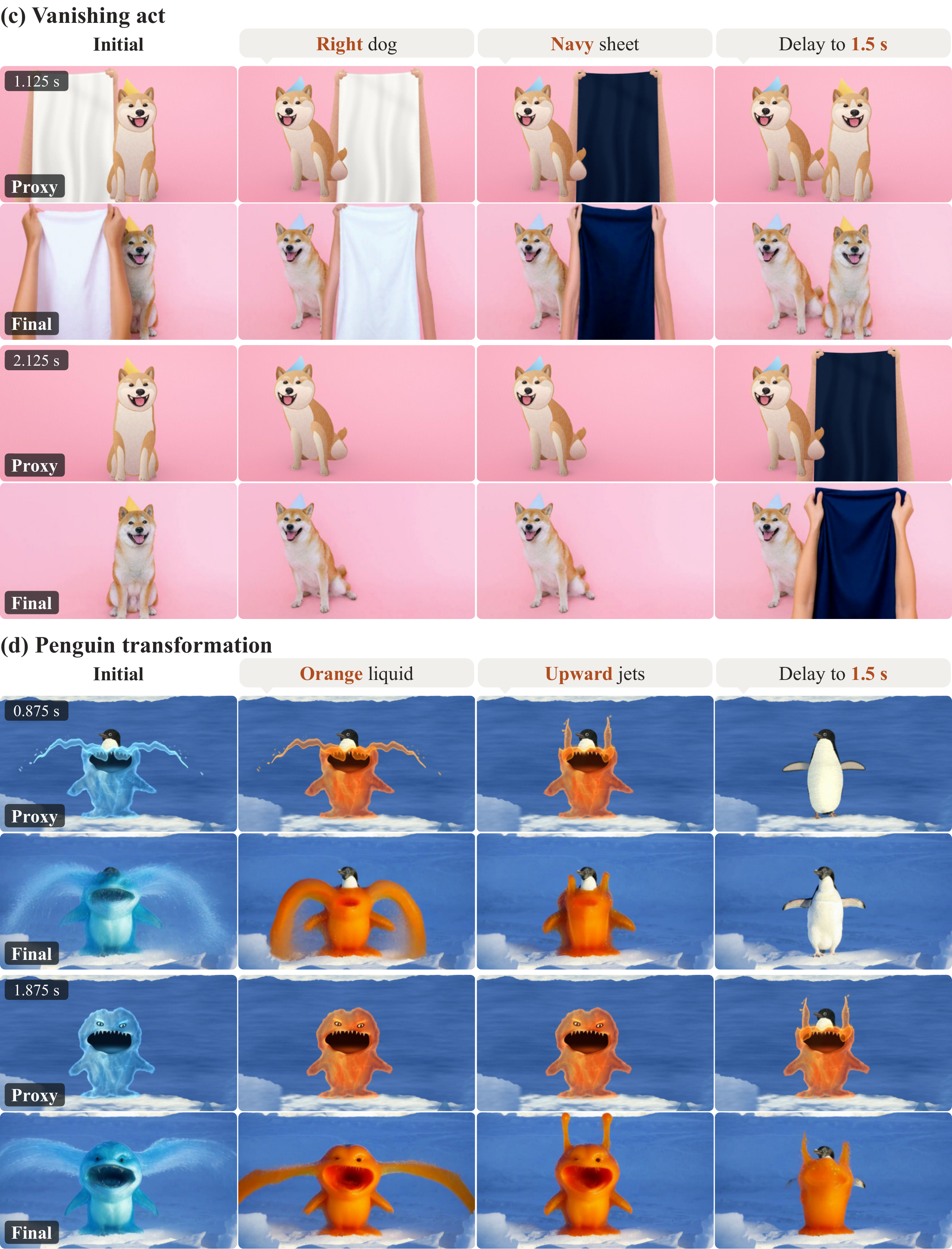}
\caption{\textbf{Retiming an effect while retaining earlier edits.} The final revision delays each effect to 1.5\,s. The last two columns show that the delay preserves (c) the selected dog and navy sheet and (d) the orange liquid and upward motion.}
\Description{The navy sheet covers the right dog later in the shot. The penguin transforms later with orange jets pointing upward.}
\label{fig:ed_trajectory_late}
\end{figure}

\noindent\textbf{Target selection.} The first two edits transfer the disappearance from the left dog to the right and change the sheet from white to navy (Fig.~\ref{fig:ed_trajectory_late}c). After retiming, both dogs remain visible at 1.125\,s. At 2.125\,s, the navy sheet covers the right dog, preserving both earlier choices.

\smallskip
\noindent\textbf{Motion and color.} The first two edits turn the ice-blue liquid orange and redirect the lateral streams upward (Fig.~\ref{fig:ed_trajectory_late}d). After the delay, the penguin remains intact at 0.875\,s. At 1.875\,s, orange jets rise beside its head in both the proxy and the final shot, preserving the revised color and direction.

\clearpage
\section{Editing Efficiency through Program Reuse}
\label{sec:ed_cost}

Program reuse lets an agent revise a single rule that governs many frames. We measure how this locality affects the amount of code changed, the number of previews, and the cost of each revision.

\paragraph{Experimental design.}
We compare 60 matched revisions from Appendix~\ref{sec:ed_round}, excluding the shared initial program. Both strategies use GPT-6.2 Sol in Codex, the same harness, and up to three previews per revision. We count additions and deletions in \texttt{proxy.mjs} relative to the preceding round, including formatting changes. A line replacement counts as one deletion and one addition. Wall time includes service and scheduling delays with up to nine concurrent jobs.

\begin{table}[!ht]
\caption{\textbf{Editing efficiency through program reuse.} Across 60 matched revisions, incremental editing reduces median code changes from 715 to 9 lines and median authoring and preview time by 76\%. All entries are medians per revision. Timing excludes final diffusion rendering. Token counts come from the Codex CLI.}
\label{tab:ed_cost}
\centering
\begin{tabular}{lrrrr}
\toprule
Strategy & Changed lines & Preview renders & Tokens & Time (s) \\
\midrule
Reprogram & 715 & 2 & 34,957.5 & 264.2 \\
Incremental editing & 9 & 1 & 22,765.5 & 63.5 \\
\bottomrule
\end{tabular}
\end{table}

\paragraph{Scope of a revision.}
Reprogramming rebuilds the entire scene, so even unchanged objects can acquire new geometry definitions, names, and animation routines. Incremental editing confines changes to the relevant rules, reducing median additions and deletions by 98.7\% (Table~\ref{tab:ed_cost}). Changing the sheet from white to navy in Fig.~\ref{fig:ed_trajectory_late}c required one deletion and two additions in the material shader, leaving target selection and motion intact.

\paragraph{Authoring and preview time.}
Incremental editing was faster in all 60 comparisons and required fewer previews in 57. Reusing the scene reduced the median number of previews from two to one, saving a full animation render and inspection. Median authoring and preview time fell from 264.2 to 63.5\,s, and median token use fell by 35\%.

\begin{figure}[!ht]
\centering
\includegraphics[width=.83\linewidth]{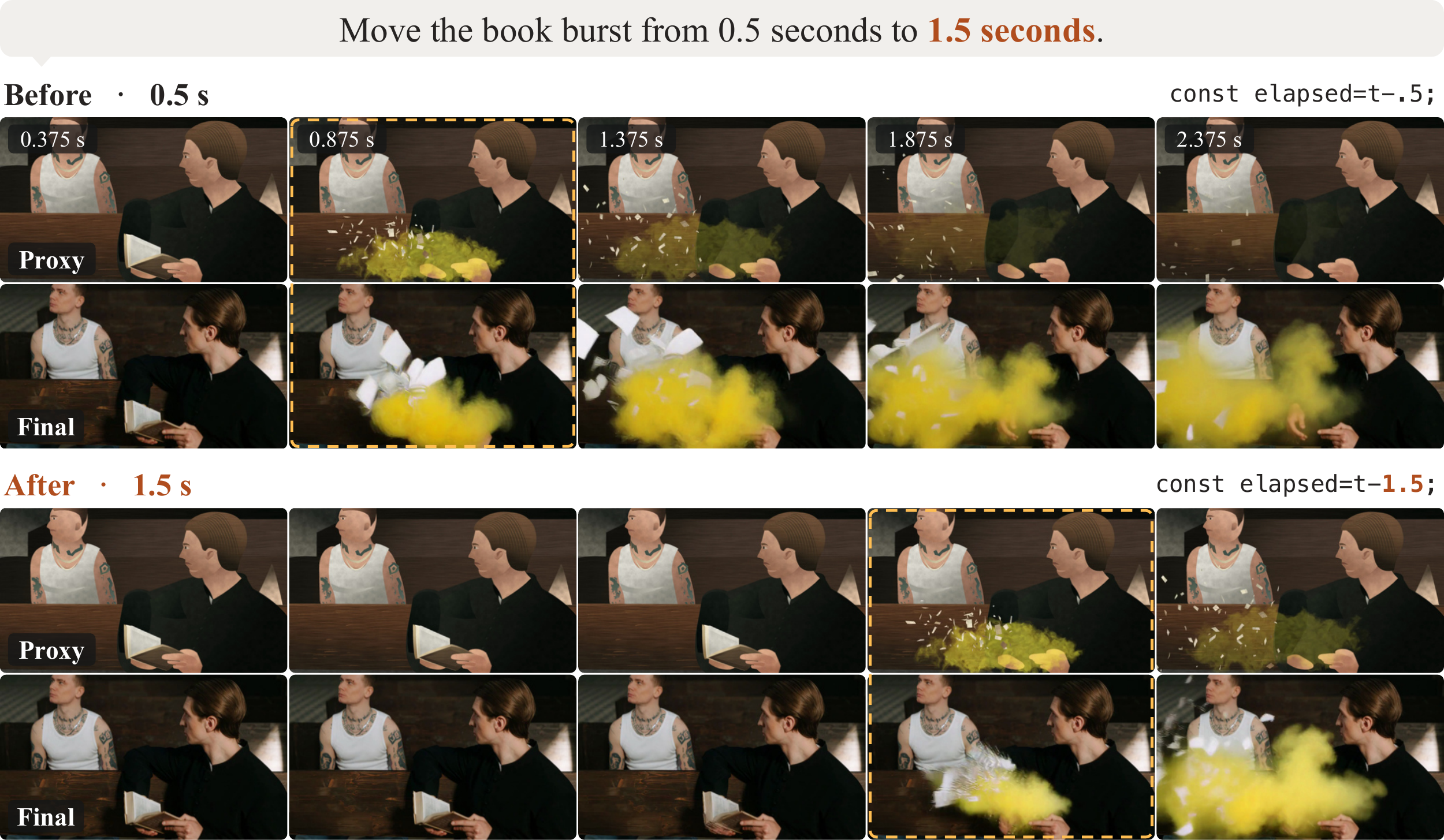}
\caption{\textbf{Coordinated retiming through a shared program variable.} Changing one line delays both smoke and paper fragments by one second while preserving their relative timing. The agent updates the prompt accordingly. Time-matched proxy and final frames show the shift from a 0.5\,s onset to 1.5\,s.}
\Description{The book remains intact for an additional second before yellow smoke and paper fragments appear together.}
\label{fig:ed_book}
\end{figure}

\paragraph{Retiming coupled effects.}
The smoke and paper fragments in Fig.~\ref{fig:ed_book} share a local clock. Shifting its origin moves both events together, so at 1.375\,s smoke obscures the book only in the original shot. Incremental editing replaces one line, whereas rebuilding the scene for the same request yields 219 deletions and 382 additions.

\clearpage
\section{Limitations}
\label{sec:suppl_limitations}

Fine-grained control in CodeVFX depends on the underlying language model's ability to plan an effect and translate that plan into executable code. When a request involves several interacting events, the model must coordinate their timing and spatial relationships throughout the shot. Errors in this planning can propagate through the proxy video to the final render, even when the program executes correctly. As language models improve at planning and programming, we expect CodeVFX to generate proxies that more faithfully capture user intent.

\fi
\end{document}